\documentclass{article}

\usepackage[utf8]{inputenc}
\usepackage[T1]{fontenc}
\usepackage{microtype}
\usepackage{graphicx}
\usepackage{booktabs}
\usepackage[hidelinks]{hyperref}
\usepackage[preprint]{icml2027}
\hypersetup{pdfsubject={Preprint}}
\usepackage{xurl}
\usepackage{amsmath,amssymb}
\usepackage{enumitem}
\setlist{nosep,leftmargin=1.4em}

\graphicspath{{figures/}}

\icmltitlerunning{Scaling Laws of Machine Learning Conference Peer Review}

\begin{document}

\twocolumn[
  \icmltitle{Scaling Laws of Machine Learning Conference Peer Review}

  \begin{icmlauthorlist}
    \icmlauthor{Rylan Schaeffer}{stanford}
  \end{icmlauthorlist}

  \icmlaffiliation{stanford}{Department of Computer Science, Stanford University}

  \icmlcorrespondingauthor{Rylan Schaeffer}{rschaef@cs.stanford.edu}

  \icmlkeywords{peer review, machine learning conferences, scaling laws, awards}

  \vskip 0.3in
]

\printAffiliationsAndNotice{}

\begin{abstract}
Submissions to machine learning conferences have grown exponentially over the past decade.
Under this increasing strain, how well does peer review succeed at identifying good papers to accept and strong papers to award?
We answer with a model of the review process, grounded in how a submission fares when two independent committees review it, and calibrated to the NeurIPS 2014 and 2021 experiments.
The answer depends primarily on how each tier---Accepted, Spotlight, Oral, Best Papers---scales with the number of submissions.
We find that: (1) The number of submissions in each tier follows a power law in the number of submissions $N$; (2) Best Papers ($N^0$) are a lottery among good papers that become ever less meritocratic as submissions grow; (3) Acceptances ($N^{1.05}$) are invariant to conference size, but remain coin tosses; (4) Oral or Better ($N^{0.59}$) \& Spotlight or Better ($N^{0.70}$) live in the middle; (5) Chairs give about half of the awards to papers the scores would not pick, usually without saying why; (6) More reviewers cannot fix the award process, because the chair unilaterally decides; and (7) In an extension of the model to papers that look better than they are (e.g., a mistuned baseline or an exaggerated result), a second review confirms rather than catches them, and if 1 in 100 papers looks 2 points better on a 1-to-10 scale, they win nearly 1 in 5 Best Paper places undeservedly.
These conclusions are robust to modeling assumptions we tested, including rubric scores, noise distributions, and reviewer inattention.
Overall, ML conference peer review is largely a lottery at every tier, and its awards become more of a lottery as conferences grow.
We recommend that machine learning conferences (a) drop the meritocratic facade and allocate acceptances and awards by explicit lottery, (b) reduce the number of submissions, or (c) commit to more independent chair reviewers and test by duplicating award decisions.
\end{abstract}

\section{Introduction}

Machine learning (ML) conference peer review serves two functions: it accepts good papers, and it elevates strong papers into Spotlights, Orals and Best Papers.
Both functions matter beyond the conference: awards capture the attention of a community that cannot read every paper, and accepted papers enter a scientific record that has no robust mechanism to correct them \citep{schaeffer2025refutations}.

\begin{figure*}[t]
\centering
\includegraphics[width=\textwidth]{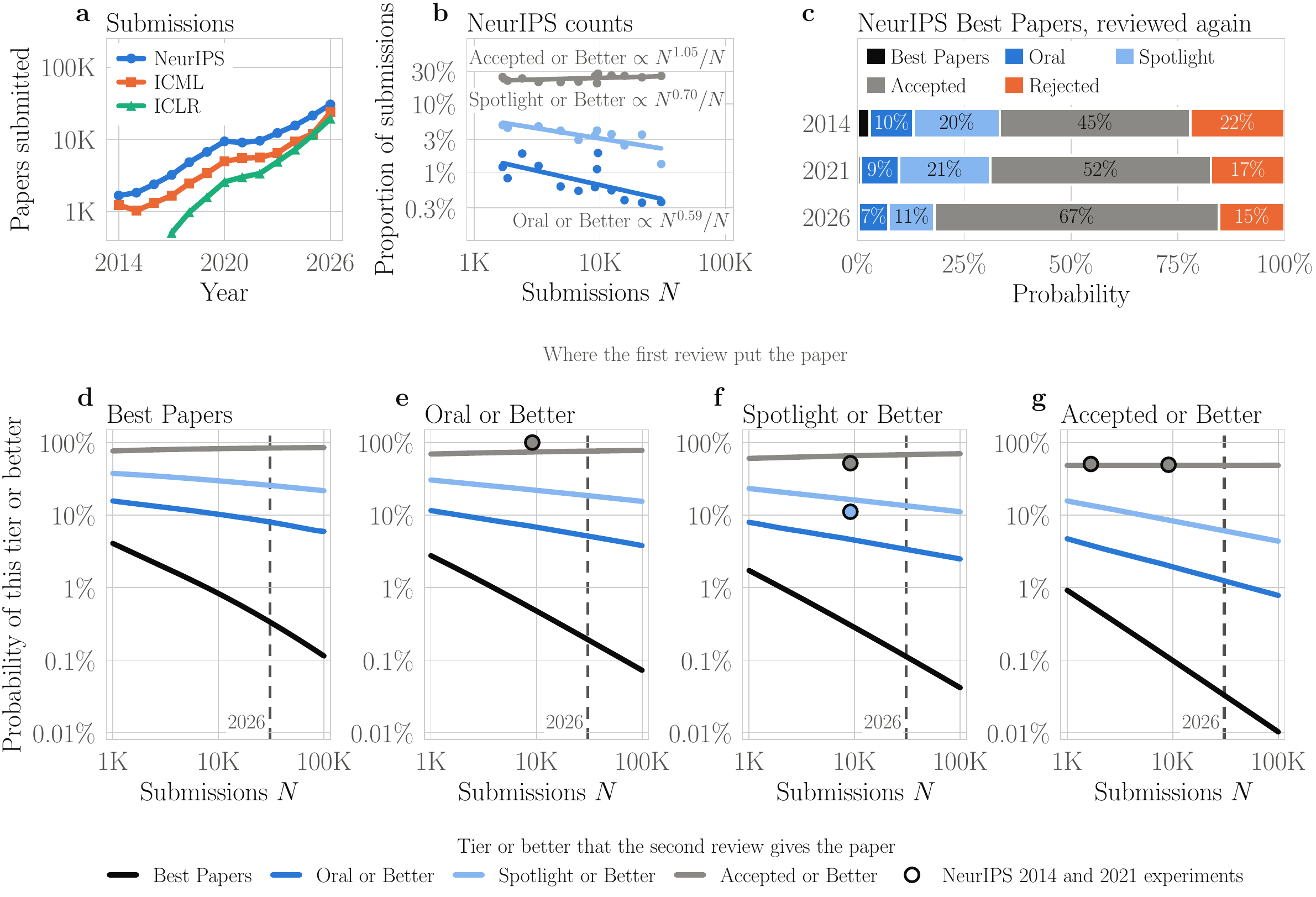}
\caption{\textbf{Conferences Grow Exponentially, Award Tiers Do Not Keep Pace, Acceptance Is a Coin Toss, and More Prestigious Awards Become Lotteries Faster as Submissions Grow.}
(a) Conference submissions by year. (b) NeurIPS counts by proportion (markers) and fitted power laws (lines). In 2016 and 2022, with no Spotlight tier, the Oral count includes Spotlights; Best Papers, 1 to 13 a year, are too few to draw. (c) The tier a second independent review gives the model's Best Papers at NeurIPS 2014, 2021 and 2026 submissions. (d--g) Where a second independent review places a paper that the first review made one of the Best Papers, Oral or Better, Spotlight or Better, or Accepted or Better, against submissions $N$.
Dashed line: NeurIPS 2026 submissions. Markers: the NeurIPS 2014 and 2021 experiments, the proportion of one committee's papers in a tier or better that the other committee accepted or put in the same tier or better. The Accepted or Better papers sit on the model's line, whereas the 2021 Spotlight or Better papers sit below it (Section~\ref{sec:award}).
}
\label{fig:main}
\end{figure*}

Both functions have also been under increasing strain, with submissions growing 29\% per year at NeurIPS, 34\% at ICML and 50\% at ICLR \citep{neurips_factsheets,icml_factsheets,iclr_factsheets,csconfstats} (Fig.~\ref{fig:main}a).
The peer review process has stayed largely the same: a few reviews per paper, and a final call by area chairs.
How well does the ML conference peer review process perform under this increasing strain?

\begin{figure*}[t]
\centering
\includegraphics[width=\textwidth]{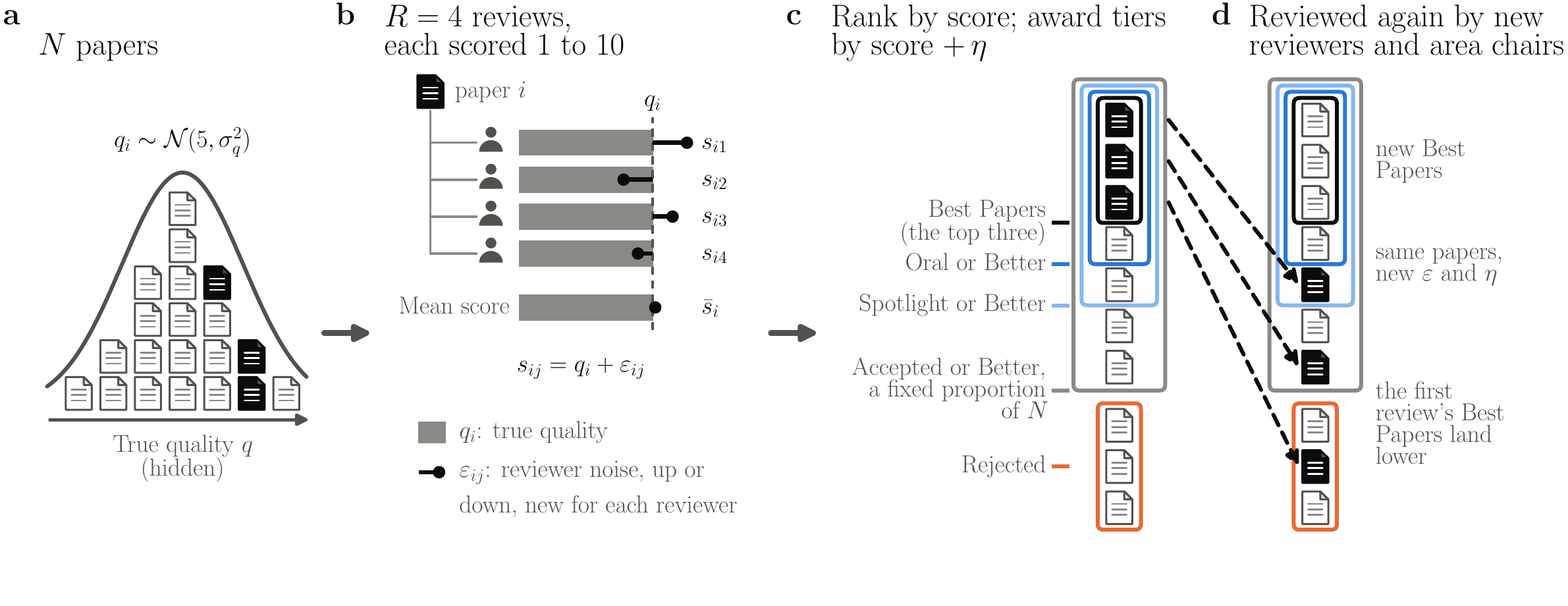}
\caption{\textbf{A Grounded, Calibrated Model of Machine Learning Conference Peer Review: Scores Are Hidden Quality plus Reviewer Noise, Awards Add the Chairs' Call, and a Second Review Redraws All Noise.} (a) Each of $N$ submissions has a hidden true quality $q$; black marks the three to-be Best Papers. (b) Each of the paper's $R=4$ reviewers reports the integer from 1 to 10 nearest to $s_{ij}=q_i+\varepsilon_{ij}$: its quality (dashed line) plus the reviewer's own noise $\varepsilon$. Each paper's score is the mean of the four. (c) A fixed proportion of the papers with the highest scores is accepted. Within them, the award tiers are cut on the score plus the chairs' call $\eta$: the first three are the Best Papers, then Orals, then Spotlights, with the rest Accepted. (d) A second review by new reviewers and area chairs keeps quality but redraws $\varepsilon$ and $\eta$: here the first review's Best Papers become a Spotlight, an Accepted paper and a Rejected one.}
\label{fig:schematic}
\end{figure*}

Because true quality is not observable, we ground the analysis in what can be measured: an independent second review. Two experiments, at NeurIPS 2014 and 2021, sent submissions to two independent committees (Table~\ref{tab:experiments}; Fig.~\ref{fig:main}g) \citep{lawrence2014nips,cortes2021inconsistency,beygelzimer2023neurips}.
We create a model of the ML peer review process, calibrate it to the empirical data, and ask how each outcome (Rejected, Accepted, Spotlight, Oral, Best Paper) scales with the number of submissions. We find:

\textbf{1. The number of papers in each tier follows a power law in the number of submissions $N$.} Acceptances are a constant proportion ($N^{1.05}$), Spotlight or Better ($N^{0.70}$) and Oral or Better ($N^{0.59}$) grow more slowly, and Best Papers (median 2.5, mean 3.5) do not grow with submissions but remain constant ($N^0$) (Fig.~\ref{fig:main}b).

\textbf{2. Best Papers ($N^0$) are a lottery among good papers, and become less meritocratic as submissions grow.} From NeurIPS 2014 to 2026 the chance that a second review confirms the Best Papers fell from 2.9\% to 0.33\% (Fig.~\ref{fig:main}c). No variant of the model that fits the data changes this.

\textbf{3. Acceptances ($N^{1.05}$) are invariant to conference size, but remain coin tosses.} A second review accepts about half of the accepted papers at every size: twice the 25\% it accepts of all submissions, and three times the 17\% it accepts of the papers the first review rejected (Section~\ref{sec:accept}).

\textbf{4. Oral or Better ($N^{0.59}$) and Spotlight or Better ($N^{0.70}$) fall faster than Acceptances but more slowly than Best Papers.} A paper keeps Oral or Better 12\% of the time at 1,000 submissions and 4\% at 100,000, and Spotlight or Better 23\% and 11\% (Section~\ref{sec:between}).

\textbf{5. Chairs give about half of the awards to papers the scores would not pick, usually without saying why.} At NeurIPS 2021 only 26 of the 53 Oral and Spotlight papers were among their committee's top-scored papers, and in 30 of the 50 award pairs the meta-review gave the higher tier with no stated grounds. Awards based on the scores over-predict the committees' agreement; one chair judgement per paper brings it close to the observed level (Section~\ref{sec:award}).

\textbf{6. More reviewers cannot fix the awards, because the chair makes the final call.} Reviewers' scores are averaged, so their noise shrinks as reviewers are added, but the chair then picks awards with a single judgement. Repairing the awards requires scaling the number of chairs who decide after the reviews are in (Section~\ref{sec:best}; Table~\ref{tab:levers}).

\textbf{7. Papers that look better than they are win award places they do not deserve, and a second review cannot catch them.} We extend the model with \emph{inflated} papers: papers that look better to their reviewers than they are, for example because of a mistuned baseline or an exaggerated result. A paper's \emph{inflation} is how much better it looks, in points of the 1-to-10 review scale. Both reviews see the same inflation, so a second review confirms these papers rather than catching them. If 1 in 100 papers looks 2 points better than it is, nearly 1 in 5 of NeurIPS 2026's Best Paper places is won by an inflated paper that does not deserve it (Section~\ref{sec:inflated}).

We conclude with opinionated recommendations for how ML conference peer review should change.
For related work, please see Appendix~\ref{app:related}.

\section{Each Tier's Count Follows a Power Law with Submissions}\label{sec:tiers}

At NeurIPS the counts of Accepted or Better, Spotlight or Better, Oral or Better and Best Papers have not grown alike.
We focus on this because, as we shall see, how a tier grows with the number of submissions $N$ decides how well a second review reproduces it (Sections~\ref{sec:bestpaper} to~\ref{sec:between}).
We fit the yearly counts of Accepted or Better, Spotlight or Better, Oral or Better and Best Papers from 2014 to 2026 as power laws $cN^b$, by least squares on log scales (Fig.~\ref{fig:main}b draws the first three as proportions of submissions, $cN^b/N$). We fit the separate Spotlight and Oral tiers the same way.

\textbf{Best Papers do not grow at all.} NeurIPS named 1 to 13 a year from 2014 to 2025 (median 2.5, mean 3.5; Appendix~\ref{app:bestpapers}), so we model them as a \emph{constant number} ($N^0$).

\textbf{Acceptance keeps pace with submissions.}
The accepted papers, Accepted or Better, grow as $N^{1.05}$, a \emph{constant proportion} of submissions, around 25\%.

\textbf{Oral or Better and Spotlight or Better live in between.}
NeurIPS's Oral count, which includes its Best Papers and so counts Oral or Better, grows as $0.30\,N^{0.59}$, and Spotlight or Better as $0.48\,N^{0.70}$: more slowly than submissions, so each is an ever smaller proportion over time. As separate tiers, Orals grow as $0.18\,N^{0.63}$ and Spotlights as $0.34\,N^{0.72}$.

\section{Methods: A Calibrated Model of Two Independent Review Processes}\label{sec:methods}

A paper's quality is not externally visible, so we ground the analysis in what can be measured: review the same submissions twice, independently, and compare the outcomes. NeurIPS ran exactly this experiment in 2014 and 2021, sending about a tenth of its submissions to two independent program committees, each with its own reviewers and area chairs \citep{lawrence2014nips,cortes2021inconsistency,beygelzimer2023neurips}; we calibrate our model to their data.
But the experiments did so at only two sizes, 1,678 and 9,122 submissions, and mostly at acceptance; neither duplicated the Best Papers (Table~\ref{tab:experiments}).

\subsection{The Model}\label{sec:model}

\textbf{A paper's score is its quality plus noise.} Each of $N$ submissions has a hidden true quality $q_i$, drawn from a Gaussian distribution with mean 5 and standard deviation 1.2 on the 1-to-10 scale (Fig.~\ref{fig:schematic}). Each of its $R=4$ reviewers reports the integer from 1 to 10 nearest to $s_{ij}=q_i+\varepsilon_{ij}$, where reviewer noise $\varepsilon_{ij}$ is independent for every reviewer. The paper's score $\bar s_i$ is the mean of its four reviews, and the 25\% of papers with the highest scores are accepted, ties broken at random. This is the review form of the NeurIPS 2021 experiment: NeurIPS's 1-to-10 scale of 2014 to 2024 and its four reviews per paper since 2020.

\begin{figure*}[t]
\centering
\includegraphics[width=\textwidth]{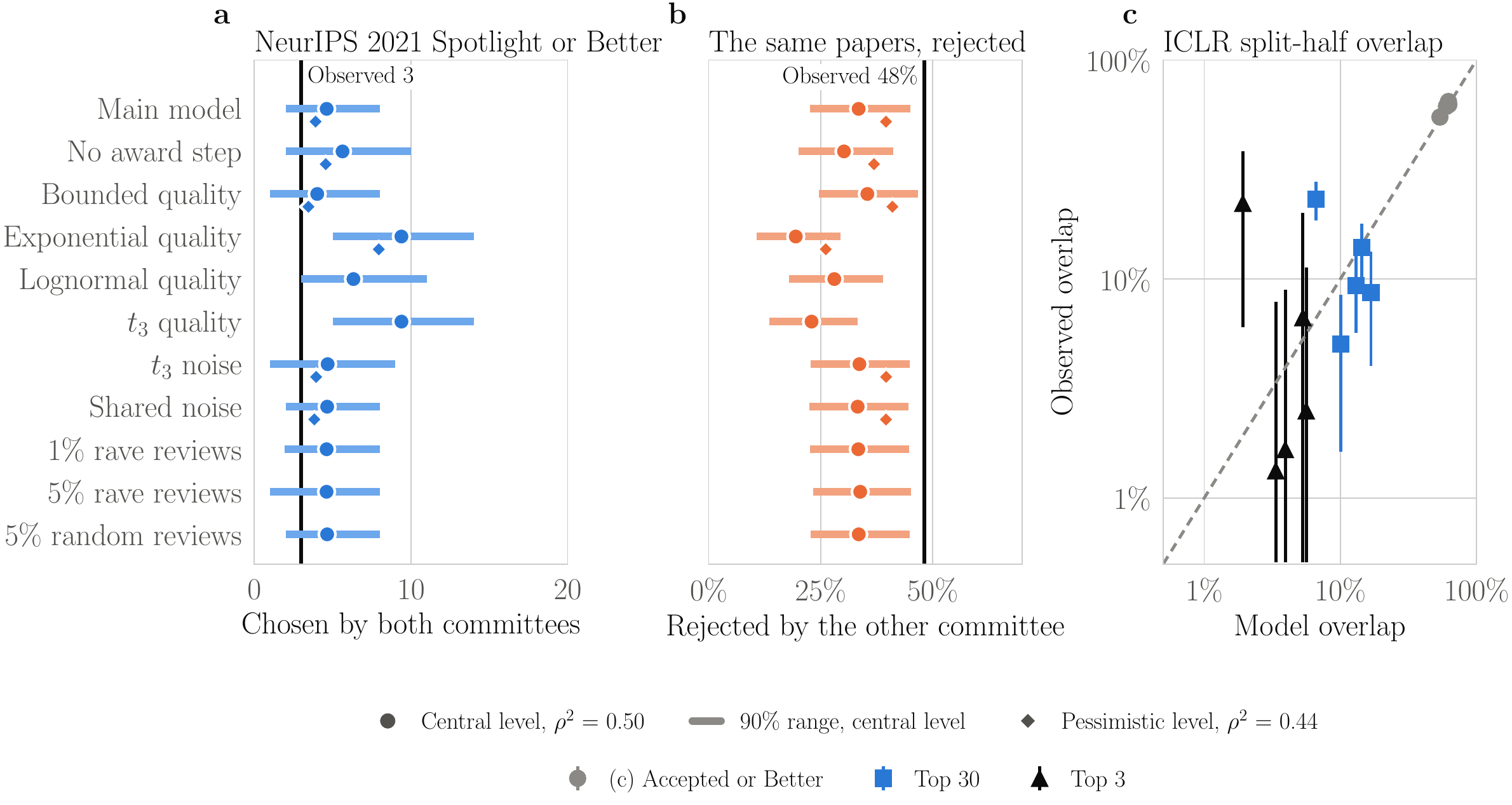}
\caption{\textbf{The Model Matches ICLR's Agreement on Acceptance, but Every Version Predicts More Agreement on Awards than the NeurIPS 2021 Data Showed.} (a) NeurIPS 2021: the number of papers that both committees made Spotlight or Better, as predicted by the main model, by the model whose awards follow the scores alone (``No award step'', $\sigma_\eta=0$) and by each variant of Appendix~\ref{app:variants}. Circles: mean over 4K replays of the experiment; bars: the range of 90\% of those replays; diamonds: mean at the pessimistic level, for the variants refitted at that level. (b) The proportion of one committee's Spotlight or Better papers that the other committee rejected. (c) ICLR 2021--2025, each paper's reviews split into two halves that each decide again: the overlap of the two halves' Accepted or Better, top-30 and top-three sets, one marker per year. Bars: standard deviation over 200 random splits; dashed line: observed equals model.}
\label{fig:validation}
\end{figure*}

\textbf{The chairs decide the awards.} After acceptance, the area, senior area and program chairs choose the Spotlights, Orals and Best Papers.
We model it as the \emph{award ordering} $\bar s_i+\eta_i$: the score plus the \emph{chairs' call} $\eta_i$, one Gaussian draw per paper with standard deviation $\sigma_\eta=0.59$, fitted to the NeurIPS 2021 award decisions. We call this the \emph{main model}.

\textbf{Every paper gets exactly one of five tiers.} The tiers are separate, like gold, silver and bronze. The \emph{Best Papers} are the first three papers of the award ordering. The \emph{Orals} are the next papers of the ordering: NeurIPS presents its Best Papers as Orals, so the Best Papers and the Orals together fill NeurIPS's count of Orals. The \emph{Spotlights} are the next papers, as many as NeurIPS's Spotlight count. The rest of the papers above the acceptance bar are \emph{Accepted}, with no award, and the others are \emph{Rejected}. A tier together with every tier above it is named in full, e.g., \emph{Spotlight or Better}.

\textbf{A second review keeps each paper's quality and redraws all the noise.} As in the two NeurIPS experiments, new reviewers and area chairs review the same papers: every $\varepsilon$ and $\eta$ is drawn anew, and the second review makes its own acceptance and award decisions. The \emph{overlap} of a tier or a set is the proportion of the papers one review puts there that the other also puts there; for a tier, it is the chance that a paper keeps its tier. For the Best Papers this is \emph{Best Papers again}: the second review also ranks one of the first review's Best Papers among its own three (Appendix~\ref{app:computation}).

\subsection{Calibration, Validation and Robustness}\label{sec:faithful}

\textbf{The experiments' acceptance decisions set the reviewer noise.} Each NeurIPS committee rejected 49\% to 52\% of the papers the other accepted (Table~\ref{tab:experiments}), and we set the noise to reproduce this. We report it as the \emph{reliability} $\rho^2$, the correlation between a paper's scores in two independent reviews: 0.50, which matches NeurIPS 2021's 51\% disagreement, with 0.44 and 0.71, derived from NeurIPS 2014's disagreement \citep{price2014nips} and ICLR's review scores \citep{berenslab_iclr}, as pessimistic and optimistic levels. Results are at 0.50, with the range over the three levels in parentheses (Appendix~\ref{app:computation}).

\textbf{The model predicts ICLR's split-half decisions without being fitted to them.} ICLR publishes every review, and \citet{paperlists} collects their scores, so we split each paper's reviews into two halves and let each half accept its top papers. Given only how well the halves' scores correlate, the model predicts that they decide 29\% to 33\% of papers differently across ICLR 2021 to 2025, against 29\% to 32\% observed, and that their Accepted or Better sets overlap by 54\% to 63\%, against 55\% to 65\% (Fig.~\ref{fig:validation}c; Appendix~\ref{app:iclr}).

\textbf{No assumption the data leave open changes the conclusions.}\label{sec:sure} The data fix how reliable scores are near the acceptance bar, but not how far the best papers stand apart, how often a review misses badly, or which score scale a venue uses. We varied each, refitting every variant to the data: four shapes of quality (bounded, exponential, lognormal and $t_3$), heavy-tailed reviewer noise, noise shared by all of a paper's reviewers, careless reviewers, every review form that NeurIPS, ICML and ICLR have used, and continuous scores. In every case a second review usually accepts the Best Papers, but makes them Best Papers again less often as submissions grow. Acceptance stays the same at every size. At NeurIPS 2026 size only $t_3$ quality changes where the Best Papers usually land, as Orals rather than Accepted, and the 2021 award decisions reject it (Appendix~\ref{app:robustness}).

\section{Best Papers Become More of a Lottery as Submissions Grow}\label{sec:bestpaper}

Best Papers are a conference's strongest statement of merit and, as a constant number, the tier most exposed to growth.

\textbf{A second review would almost always accept NeurIPS 2026's Best Papers, but almost never make them Best Papers again.} At NeurIPS 2026's roughly 31,000 submissions a second review accepts one of the Best Papers 85\% of the time (77\% to 99\%), but makes it Spotlight or Better only 18\% of the time (13\% to 45\%). The chance of Best Papers again is 0.33\% (0.19\% to 1.7\%). Most often, 67\% of the time (54\% to 67\%), a second review makes one of the Best Papers Accepted, with no award (Fig.~\ref{fig:main}c). The Best Papers are good papers that won the lottery.

\textbf{Growth has made the draw ever less meritocratic.} From NeurIPS 2014 to 2021 to 2026 the chance of Best Papers again fell from 2.9\% to 0.85\% to 0.33\%. The chance that a second review makes one of the Best Papers Accepted, with no award, rose from 45\% to 52\% to 67\% (Fig.~\ref{fig:main}c).

\textbf{The Best Papers' lead is partly luck, and growth enlarges the luck.} The first three papers of the award ordering are both good and lucky: their quality is high, and so, usually, are their reviewer noise and chairs' call. A second review keeps the quality but redraws the luck, so the papers fall back toward the others. This is regression to the mean \citep{smith2006optimizer,denrell2012top}. A paper that one review places $a$ standard deviations above the mean of its award ordering is expected only $\rho_a^2 a$ above the mean of the other's, where $\rho_a^2=0.45$, the correlation of two reviews' award orderings, lies below $\rho^2=0.50$ because of the chairs' call. The more papers compete, the more of the Best Papers' lead is luck: three papers are the top 0.3\% of 1K submissions but the top 0.003\% of 100K. Two reviews' Best Papers therefore overlap by 4.1\% at 1K submissions and 0.12\% at 100K, while their top 0.3\%, a fixed proportion, still overlap by 4.3\% at 100K (Section~\ref{sec:accept}).

\textbf{The chances fall as power laws, with no floor.} From 1,000 to 100,000 submissions the chance of Best Papers again falls from 4.1\% to 0.12\% (Fig.~\ref{fig:main}d), a power law with exponent 0.77. Any reliability short of perfect gives a positive exponent (Appendix~\ref{app:computation}), so the decline has no floor.

\section{Acceptance Is a Coin Toss at Every Size}\label{sec:accept}

\textbf{A second review rejects about half of the accepted papers, at every size.} Two reviews' Accepted or Better sets overlap by 48\% at every size from 1,000 to 100,000 submissions (Fig.~\ref{fig:main}g), as both experiments found at 1,678 and 9,122 submissions (Table~\ref{tab:experiments}). Size does not matter because a fixed proportion depends only on where a paper stands among the others: a random paper's pair of scores is distributed alike at every $N$, and each review always accepts its top 25\% \citep{taylor1939relationship,bartos2024selection}. The decision still carries information: a second review accepts 25\% of all submissions and 17\% of the papers the first rejected (18\% and 17\% in the 2014 and 2021 experiments), so an accepted paper is nearly three times as likely as a rejected one to be accepted again. Growth only multiplies the coin tosses.

\section{Orals and Spotlights Fall in Between}\label{sec:between}

\textbf{Oral or Better and Spotlight or Better lose agreement as conferences grow, but more slowly than the Best Papers.} Both grow more slowly than submissions: from 1,000 to 100,000 submissions, Oral or Better grows from 17 to 250 papers and Spotlight or Better from 65 to 1,555 (Section~\ref{sec:tiers}). Over that range, the chance that a second review keeps a paper in Oral or Better falls from 12\% to 4\%, and in Spotlight or Better from 23\% to 11\% (Fig.~\ref{fig:main}e,f). Yet it accepts these papers more often, 69\% to 78\% and 60\% to 70\% of the time, because the shrinking award tiers sit ever farther above the acceptance bar. The more a tier lags submissions, the faster growth turns it into a lottery among good papers. The NeurIPS 2021 committees agreed on their Spotlight or Better papers less still (Section~\ref{sec:award}).

\begin{figure*}[t]
\centering
\includegraphics[width=\textwidth]{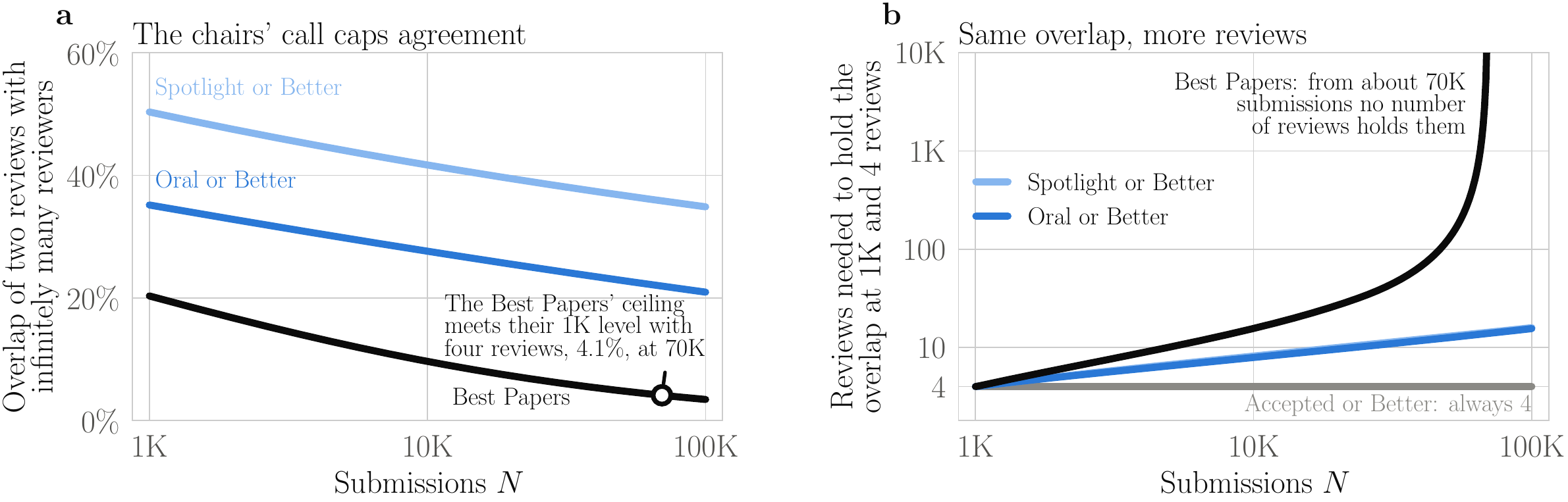}
\caption{\textbf{More Reviewers Cannot Fix the Awards, Because the Chairs' Call Caps Agreement and the Cap Falls as Submissions Grow.} (a) The ceiling: the overlap of two reviews' tiers when every paper has infinitely many reviewers, so that the two reviews differ only in the chairs' call, for Spotlight or Better and Oral or Better on NeurIPS's trends and for the Best Papers. (b) Reviews per paper that hold each tier's overlap at its value for 1,000 submissions and four reviews; the Spotlight or Better and Oral or Better curves coincide.}
\label{fig:mechanism}
\end{figure*}

\begin{table*}[t]
\centering
\small
\caption{\textbf{At 100K Submissions, Only More Reviewers and More Chair Calls Together Restore Agreement on the Best Papers.} The chance of Best Papers again at 100K submissions. Today's process, 4 reviews and 1 chair call, gives 4.1\% at 1K submissions (Section~\ref{sec:bestpaper}).}
\label{tab:levers}
\begin{tabular}{lrrr}
\toprule
 & One chair call & 16 chair calls, averaged & Scores alone \\
\midrule
4 reviews per paper & 0.1\% & 0.3\% & 0.3\% \\
16 reviews per paper & 1.2\% & 7.6\% & 9.7\% \\
\bottomrule
\end{tabular}
\end{table*}

\section{Chairs Override the Scores, So More Reviewers Cannot Fix the Awards}\label{sec:award}\label{sec:best}

To understand the role chairs play, we turn to the NeurIPS 2021 experiment: two committees independently reviewed the same submissions, each chose its own Orals and Spotlights, and their reviews and meta-reviews are public.

\textbf{At NeurIPS 2021, one committee's awards were ordinary accepted papers to the other.} The committees gave an Oral or a Spotlight to 29 and 25 papers and shared 3 (Table~\ref{tab:experiments}). Of these 54 awards, the other committee accepted 52\%, as often as any paper the first had accepted (49\%). It gave 6 of them (11\%) an award again, against 3.6 (7\%) had each committee drawn its awards at random among the papers it accepted, a difference within chance ($P=0.26$). All six Orals became Accepted, with no award. These rates sit below the model's curves in Fig.~\ref{fig:main}f, which at this size accept 66\% of the Spotlight or Better papers again and make 16\% of them Spotlight or Better again.

\textbf{Had the awards followed the scores, the committees would not have disagreed this much.} We replay the experiment as 764 papers of a 7,902-paper conference reviewed twice. With awards that follow the scores alone ($\sigma_\eta=0$), the two reviews share 5.6 award papers and each rejects 30\% of the other's, against the 3 and 48\% observed ($P=0.006$ for the rejected share; Fig.~\ref{fig:validation}a,b).

\textbf{The records show that the chairs, not the reviews, decided the awards.} A language model, Claude Opus 5.5 \citep{anthropic2026opus55}, read both committees' records for the 50 duplicated papers that at least one committee made an Oral or a Spotlight (Appendix~\ref{app:reasons}). Reviewer noise appears in most of the 50 pairs, but in 30 one committee gave a higher tier than its own scores and meta-review supported, with no stated grounds, and in 20 its area chair's own judgement drove the recommendation. Only 26 of the 53 awards went to papers the scores alone would have picked. Had both committees awarded by score, they would have shared 5.9 award papers instead of 3: the chairs halved the agreement.

\textbf{One chair judgement per paper brings the shared awards close to the observed 3.} Fitted so that 26 of 53 model awards fall among the top-scored papers, the chairs' call has $\sigma_\eta=0.59$ (90\% range over resampled pairs, 0.42 to 0.76), about the spread of mean ratings among accepted papers (SD 0.52). On the real scores it predicts 3.6 shared awards, against 3 observed; in full replays the main model predicts 4.6 shared and 33\% rejected ($P=0.32$ and $0.02$). The rejected share stays below the observed 48\%, so the model, if anything, overstates how reproducible awards are.

\begin{figure*}[t]
\centering
\includegraphics[width=\textwidth]{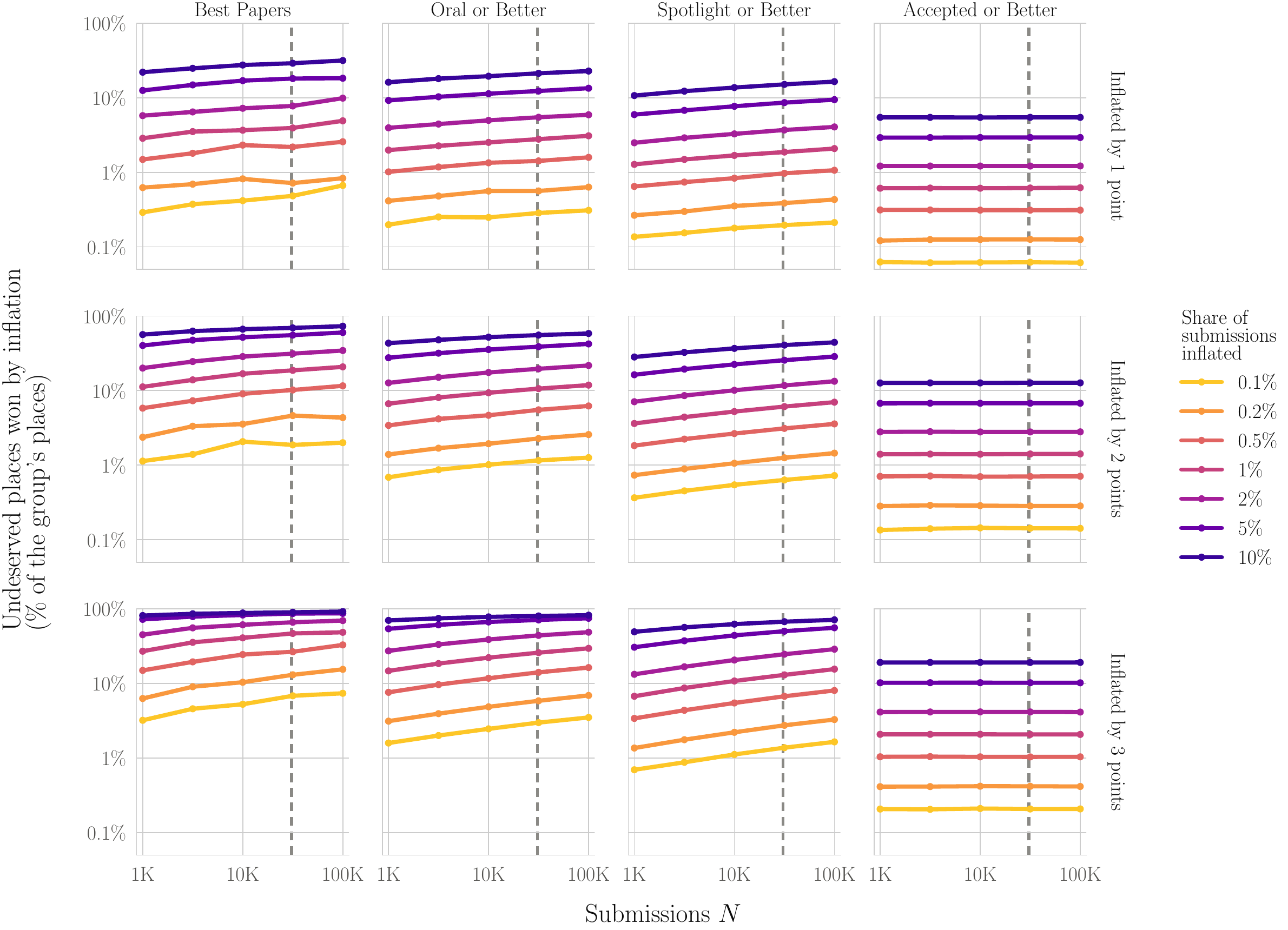}
\caption{\textbf{As Conferences Grow, Inflation Wins More of Every Award Tier but Not More of the Acceptances.} Undeserved places won by inflation, as a share of each group's places, against submissions, with NeurIPS's fitted tier sizes and acceptance at 25\%. A place is won by inflation if its paper would not hold it without its inflation, with the same reviewers and chairs, and undeserved if the paper is not among the group's $K$ best by true quality, for a group of $K$ places. Columns: the groups. Rows: the inflation $\delta$, in points of the 1-to-10 scale. Colour: the share of submissions inflated, $\pi$. Dashed line: NeurIPS 2026, whose exact values are in Fig.~\ref{fig:inflated}.}
\label{fig:inflated_growth}
\end{figure*}

\textbf{More reviewers cannot fix the awards, because the chairs' call is made once per paper.} The usual remedy for noisy review, studied for grant and fellowship review, is more reviewers per submission \citep{kaplan2008sample,snell2015menage,forscher2019many}, but averaging cancels only the reviewers' noise, not the chairs' call.

\textbf{Even infinitely many reviewers cannot hold the Best Papers' agreement.} With infinitely many reviewers the two reviews differ only in the chairs' call, and the overlap left is each tier's ceiling (Fig.~\ref{fig:mechanism}a). From 1,000 to 100,000 submissions it falls from 20\% to 3.5\% for the Best Papers, from 35\% to 21\% for Oral or Better and from 50\% to 35\% for Spotlight or Better. Holding a tier at its 1,000-submission overlap therefore takes more reviews the more the tier lags submissions (Fig.~\ref{fig:mechanism}b). Accepted or Better needs four at every size, Oral or Better and Spotlight or Better 16 at 100,000, and the Best Papers 45 at 32,000 and, beyond about 70,000, no number at all, because their ceiling drops below the 4.1\% that four reviews give them at 1,000.

\textbf{Scaling both reviewers and chairs restores it.} If $k$ chairs judged each accepted paper independently and their calls were averaged, the chairs' call would shrink as the reviewers' noise does. At 100,000 submissions neither lever alone restores the Best Papers' 1,000-submission overlap of 4.1\%: with four reviews, even awards that follow the scores alone reach 0.3\%, and 16 reviews with one chair call reach 1.2\%. Sixteen reviews and 16 chair calls reach 7.6\% (Table~\ref{tab:levers}). Repairing the awards requires scaling the number of people who decide after the reviews are in.

\section{Inflated Papers Win Award Places They Do Not Deserve}\label{sec:inflated}

So far, every paper looks to its reviewers as good as it is, up to their noise. But a paper can look better than it is, whether or not anyone intends it: a mistuned baseline, or test-set leakage, or an exaggerated result can make a paper look stronger than it is \citep{melis2018state,dacrema2019progress,kapoor2023leakage}.

\textbf{We extend the main model with inflated papers.}
The \emph{inflation} $\delta$ of a submission is in points of the 1-to-10 scale, on which quality has standard deviation 1.2.
Each submission is \emph{inflated} with probability $\pi$: every reviewer and chair, in both reviews, sees its quality as $q_i+\delta$ instead of its true quality $q_i$. What the reviewers see keeps the main model's mean and spread, so true quality narrows as inflation grows, and at every $\pi$ and $\delta$ the reviewer noise is refitted to the same 51\% disagreement (Appendix~\ref{app:inflated}): the data the main model is calibrated to cannot tell these models apart.

\textbf{A second review cannot catch inflated papers; it confirms them.} Both reviews see the same inflation. At $\pi=1\%$ and $\delta=2$, a second review rejects 3.3\% of the inflated Best Papers, against 16\% of honest ones, and makes 20\% of the inflated ones Oral or Better again, against 6.8\% (Fig.~\ref{fig:inflated_levers}a). From 0 to 3 points of inflation, the chance of Best Papers again rises from 0.36\% to 0.86\%: judged by agreement, the more inflated the awards, the more reproducible they look. Agreement, the measure of this paper and of the NeurIPS experiments, cannot see this failure.

\textbf{We count the undeserved places won by inflation.} A second review therefore cannot measure inflation's effect; we compare instead with true quality and with the same conference without inflation. A place in a group of $K$ places, such as the Best Papers or Oral or Better, is \emph{won by inflation} if its paper would not hold it without its inflation, with the same reviewers and chairs, and \emph{undeserved} if the paper is not among the group's $K$ best by true quality. Fig.~\ref{fig:inflated_growth} shows them as a share of each group's places, as conferences grow.

\textbf{If 1\% of papers inflate their results by 2 points, 18\% of NeurIPS 2026's Best Paper places are undeserved places won by inflation, against 1.4\% of its acceptances.} So are 11\% of the places in Oral or Better and 7.4\% of those in Spotlight or Better (Fig.~\ref{fig:inflated_growth}, dashed line; exact values in Fig.~\ref{fig:inflated}). Inflation lifts every inflated paper equally, but the higher a group's bar, the more of the places above it inflation decides. If 5\% to 10\% of submissions are inflated by 2 points, inflation wins 39\% to 56\% of Oral or Better's places; inflated by 3 points, as when a true 6 presents as a 9, 1\% of submissions win 46\% of the Best Paper places.

\textbf{Inflated papers mostly take places that other undeserving papers would have held.} Even without inflation, most papers in an award tier do not deserve their place, the lottery of Section~\ref{sec:bestpaper}: 98\% of NeurIPS 2026's Best Papers and 85\% of Oral or Better lie outside their group's true top. With 1\% of papers inflated by 2 points those shares barely move: the Best Papers' stays at 98\%, and Oral or Better's rises to 86\%. Inflation changes which papers win the lottery more than how many undeserving papers win it.

\textbf{As conferences grow, inflation wins more of every award tier, but not more of the acceptances.} With 1\% of submissions inflated by 2 points, undeserved places won by inflation grow from 11\% of the Best Paper places at 1,000 submissions to 21\% at 100,000, and from 6.7\% to 12\% of the places in Oral or Better, while they stay at 1.4\% of the acceptances at every size (Fig.~\ref{fig:inflated_growth}, middle row). Inflated by 1 point, they grow from 2.9\% to 4.9\% of the Best Paper places; inflated by 3 points, from 27\% to 48\%. This is the split of Sections~\ref{sec:bestpaper} and~\ref{sec:accept}: a fixed proportion's bar stays at the same place among the scores, while a constant number's bar rises with $N$, into the tail where inflated papers outnumber honest ones. With continuous scores the inflated share of a constant number of papers tends to 1 as $N$ grows, for any $\pi,\delta>0$. The 1-to-10 scale slows this: no review exceeds 10, so inflated papers tie at the top with the best honest papers, and the chairs' call decides among them.

\textbf{Catching inflated papers takes places back; adding reviewers gives inflation more.} Averaging more reviews removes the reviewers' noise but not the inflation, which then counts for more: at $\pi=1\%$ and $\delta=2$, undeserved places won by inflation are 18\% of the Best Paper places with 4 reviews per paper and 38\% with 16. If each reviewer independently sees through an inflated paper one time in four, they are 10\% and 18\%; one time in two, 4.7\% and 6.7\% (Appendix~\ref{app:inflated}). Only reviewers who catch inflation reduce it, and then more of them still let it win more.

\section{Opinionated Recommendations}\label{sec:implications}

\textbf{The community treats acceptances and awards as selections by merit, but they are largely a lottery, and the awards become more of one as conferences grow.} Acceptance is a coin toss at every size: a second review rejects about half of the papers the first accepted (Section~\ref{sec:accept}). The chance of Best Papers again fell from 2.9\% to 0.85\% to 0.33\% from NeurIPS 2014 to 2021 to 2026 (Section~\ref{sec:bestpaper}). The chairs add much of the awards' noise: at NeurIPS 2021 they halved the committees' agreement on awards (Section~\ref{sec:award}).

\textbf{(A) Drop the pretense and admit the lottery.} Conferences should stop presenting acceptances and awards as measures of merit, and allocate them by explicit lottery among submissions the review cannot separate, as proposed for grant funding and peer review \citep{fang2016lottery,heyard2022rethinking,goldberg2025principled}.

\textbf{(B) Reduce or regulate submissions, which helps the awards but not acceptance.} Conferences can cap the papers each author may submit, or limit who may submit. ICML 2027 has moved in this direction, capping each author at 20 submissions, or two for authors not eligible to review \citep{icml2027policies}. Even a cut from NeurIPS 2026's roughly 31,000 submissions to 1,000 raises the chance of Best Papers again only from 0.33\% to 4.1\% (Section~\ref{sec:bestpaper}), and acceptance stays a coin toss at any size (Section~\ref{sec:accept}).

\textbf{(C) Add chair calls as well as reviewers, and measure the result.} At 100,000 submissions neither lever alone restores the 4.1\% that today's process gives the Best Papers at 1,000: 16 reviews per paper with one chair call reach 1.2\%, and four reviews with 16 chair calls reach 0.3\%. Together, 16 reviews and 16 averaged chair calls reach 7.6\%, yet even awards that follow 16 reviews' scores alone reach only 9.7\%, so the Best Papers stay a lottery (Table~\ref{tab:levers}). Conferences should have several chairs judge each accepted paper independently, state their grounds and average their calls, and should let award tiers grow in proportion to submissions, which keeps their agreement from falling (Section~\ref{sec:bestpaper}). The next experiment that reviews the same papers twice should duplicate the award decisions too, the Best Papers included, so that these changes can be measured.

\textbf{Whichever they choose, conferences need a way to correct what review gets wrong.} A process this noisy can put papers with unresolved weaknesses in front of the whole community: at NeurIPS 2021, in 39 of the 50 award pairs (44 in a second run) one committee raised a substantive concern about a paper's claims, method or evidence that the other never raised (Appendix~\ref{app:reasons}). Once published, such papers enter a scientific record with no robust mechanism to correct them. Papers that look better than they are make this more pressing: they win award places they do not deserve, and a second review confirms them rather than catching them (Section~\ref{sec:inflated}); only checking the work, its code and its baselines, catches them. Conferences should establish a Refutations and Critiques track that reviews and publishes challenges to prior work \citep{schaeffer2025refutations}, going beyond the reproducibility track that NeurIPS added in 2026 \citep{neurips2026mlrc}.

\textbf{Code and data.} The simulation code, result tables and figure data are at \url{https://github.com/RylanSchaeffer/Scaling-Laws-of-ML-Conference-Peer-Review}. Appendix~\ref{app:computation} gives the replay counts.

\section*{AI Use Statement}

Under the close supervision of the author, Claude Opus 5.5 \citep{anthropic2026opus55} wrote most of the simulation and analysis code, carried out the analysis of the NeurIPS 2021 review records (Section~\ref{sec:award}), and drafted the text. The author directed the work, reviewed the results, and wrote the text.

\clearpage

\bibliography{refs}

\begin{thebibliography}{82}
\providecommand{\natexlab}[1]{#1}
\providecommand{\url}[1]{\texttt{#1}}
\expandafter\ifx\csname urlstyle\endcsname\relax
  \providecommand{\doi}[1]{doi: #1}\else
  \providecommand{\doi}{doi: \begingroup \urlstyle{rm}\Url}\fi

\bibitem[Anderson(2009)]{anderson2009conference}
Anderson, T.
\newblock Conference reviewing considered harmful.
\newblock \emph{ACM SIGOPS Operating Systems Review}, 43\penalty0 (2):\penalty0 108--116, 2009.
\newblock \doi{10.1145/1531793.1531815}.

\bibitem[Andrews et~al.(2024)Andrews, Kitagawa, and McCloskey]{andrews2024inference}
Andrews, I., Kitagawa, T., and McCloskey, A.
\newblock Inference on winners.
\newblock \emph{The Quarterly Journal of Economics}, 139\penalty0 (1):\penalty0 305--358, 2024.
\newblock \doi{10.1093/qje/qjad043}.

\bibitem[{Anthropic}(2026)]{anthropic2026opus55}
{Anthropic}.
\newblock System card: {Claude Opus} 5.5.
\newblock \url{https://www.anthropic.com/claude-opus-5-5-system-card}, 2026.
\newblock 22 September 2026.

\bibitem[Barto{\v{s}} \& Martinkov{\'a}(2024)Barto{\v{s}} and Martinkov{\'a}]{bartos2024selection}
Barto{\v{s}}, F. and Martinkov{\'a}, P.
\newblock Assessing quality of selection procedures: Lower bound of false positive rate as a function of inter-rater reliability.
\newblock \emph{British Journal of Mathematical and Statistical Psychology}, 77\penalty0 (3):\penalty0 651--671, 2024.
\newblock \doi{10.1111/bmsp.12343}.

\bibitem[Bechhofer(1954)]{bechhofer1954single}
Bechhofer, R.~E.
\newblock A single-sample multiple decision procedure for ranking means of normal populations with known variances.
\newblock \emph{The Annals of Mathematical Statistics}, 25\penalty0 (1):\penalty0 16--39, 1954.
\newblock \doi{10.1214/aoms/1177728845}.

\bibitem[Beygelzimer et~al.(2023)Beygelzimer, Dauphin, Liang, and Vaughan]{beygelzimer2023neurips}
Beygelzimer, A., Dauphin, Y.~N., Liang, P., and Vaughan, J.~W.
\newblock Has the machine learning review process become more arbitrary as the field has grown? {T}he {NeurIPS} 2021 consistency experiment.
\newblock \emph{arXiv preprint arXiv:2306.03262}, 2023.
\newblock \doi{10.48550/arXiv.2306.03262}.

\bibitem[Bornmann et~al.(2010)Bornmann, Mutz, and Daniel]{bornmann2010reliability}
Bornmann, L., Mutz, R., and Daniel, H.-D.
\newblock A reliability-generalization study of journal peer reviews: A multilevel meta-analysis of inter-rater reliability and its determinants.
\newblock \emph{PLoS ONE}, 5\penalty0 (12):\penalty0 e14331, 2010.
\newblock \doi{10.1371/journal.pone.0014331}.

\bibitem[Capen et~al.(1971)Capen, Clapp, and Campbell]{capen1971competitive}
Capen, E.~C., Clapp, R.~V., and Campbell, W.~M.
\newblock Competitive bidding in high-risk situations.
\newblock \emph{Journal of Petroleum Technology}, 23\penalty0 (6):\penalty0 641--653, 1971.
\newblock \doi{10.2118/2993-PA}.

\bibitem[Cicchetti(1991)]{cicchetti1991reliability}
Cicchetti, D.~V.
\newblock The reliability of peer review for manuscript and grant submissions: A cross-disciplinary investigation.
\newblock \emph{Behavioral and Brain Sciences}, 14\penalty0 (1):\penalty0 119--135, 1991.
\newblock \doi{10.1017/S0140525X00065675}.

\bibitem[Cole et~al.(1981)Cole, Cole, and Simon]{cole1981chance}
Cole, S., Cole, J.~R., and Simon, G.~A.
\newblock Chance and consensus in peer review.
\newblock \emph{Science}, 214\penalty0 (4523):\penalty0 881--886, 1981.
\newblock \doi{10.1126/science.7302566}.

\bibitem[Coles et~al.(1999)Coles, Heffernan, and Tawn]{coles1999dependence}
Coles, S., Heffernan, J., and Tawn, J.
\newblock Dependence measures for extreme value analyses.
\newblock \emph{Extremes}, 2\penalty0 (4):\penalty0 339--365, 1999.
\newblock \doi{10.1023/A:1009963131610}.

\bibitem[Cortes \& Lawrence(2021)Cortes and Lawrence]{cortes2021inconsistency}
Cortes, C. and Lawrence, N.~D.
\newblock Inconsistency in conference peer review: Revisiting the 2014 {NeurIPS} experiment.
\newblock \emph{arXiv preprint arXiv:2109.09774}, 2021.

\bibitem[Coup{\'e}(2013)]{coupe2013peer}
Coup{\'e}, T.
\newblock Peer review versus citations---an analysis of best paper prizes.
\newblock \emph{Research Policy}, 42\penalty0 (1):\penalty0 295--301, 2013.
\newblock \doi{10.1016/j.respol.2012.05.004}.

\bibitem[David \& Galambos(1974)David and Galambos]{david1974asymptotic}
David, H.~A. and Galambos, J.
\newblock The asymptotic theory of concomitants of order statistics.
\newblock \emph{Journal of Applied Probability}, 11\penalty0 (4):\penalty0 762--770, 1974.
\newblock \doi{10.1017/S0021900200118194}.

\bibitem[David \& Nagaraja(2003)David and Nagaraja]{david2003order}
David, H.~A. and Nagaraja, H.~N.
\newblock \emph{Order Statistics}.
\newblock Wiley Series in Probability and Statistics. Wiley, third edition, 2003.
\newblock \doi{10.1002/0471722162}.

\bibitem[David et~al.(1977)David, O'Connell, and Yang]{david1977rank}
David, H.~A., O'Connell, M.~J., and Yang, S.-S.
\newblock Distribution and expected value of the rank of a concomitant of an order statistic.
\newblock \emph{The Annals of Statistics}, 5\penalty0 (1):\penalty0 216--223, 1977.
\newblock \doi{10.1214/aos/1176343756}.

\bibitem[Denrell \& Liu(2012)Denrell and Liu]{denrell2012top}
Denrell, J. and Liu, C.
\newblock Top performers are not the most impressive when extreme performance indicates unreliability.
\newblock \emph{Proceedings of the National Academy of Sciences}, 109\penalty0 (24):\penalty0 9331--9336, 2012.
\newblock \doi{10.1073/pnas.1116048109}.

\bibitem[Efron(2011)]{efron2011tweedie}
Efron, B.
\newblock Tweedie's formula and selection bias.
\newblock \emph{Journal of the American Statistical Association}, 106\penalty0 (496):\penalty0 1602--1614, 2011.
\newblock \doi{10.1198/jasa.2011.tm11181}.

\bibitem[Erosheva et~al.(2021)Erosheva, Martinkov{\'a}, and Lee]{erosheva2021zero}
Erosheva, E.~A., Martinkov{\'a}, P., and Lee, C.~J.
\newblock When zero may not be zero: A cautionary note on the use of inter-rater reliability in evaluating grant peer review.
\newblock \emph{Journal of the Royal Statistical Society Series A: Statistics in Society}, 184\penalty0 (3):\penalty0 904--919, 2021.
\newblock \doi{10.1111/rssa.12681}.

\bibitem[Esarey(2017)]{esarey2017does}
Esarey, J.
\newblock Does peer review identify the best papers? {A} simulation study of editors, reviewers, and the scientific publication process.
\newblock \emph{PS: Political Science \& Politics}, 50\penalty0 (4):\penalty0 963--969, 2017.
\newblock \doi{10.1017/S1049096517001081}.

\bibitem[Fang \& Casadevall(2016)Fang and Casadevall]{fang2016lottery}
Fang, F.~C. and Casadevall, A.
\newblock Research funding: the case for a modified lottery.
\newblock \emph{mBio}, 7\penalty0 (2):\penalty0 e00422--16, 2016.
\newblock \doi{10.1128/mBio.00422-16}.

\bibitem[Fang et~al.(2016)Fang, Bowen, and Casadevall]{fang2016percentile}
Fang, F.~C., Bowen, A., and Casadevall, A.
\newblock {NIH} peer review percentile scores are poorly predictive of grant productivity.
\newblock \emph{eLife}, 5:\penalty0 e13323, 2016.
\newblock \doi{10.7554/eLife.13323}.

\bibitem[Feliciani et~al.(2019)Feliciani, Luo, Ma, Lucas, Squazzoni, Maru{\v{s}}i{\'c}, and Shankar]{feliciani2019scoping}
Feliciani, T., Luo, J., Ma, L., Lucas, P., Squazzoni, F., Maru{\v{s}}i{\'c}, A., and Shankar, K.
\newblock A scoping review of simulation models of peer review.
\newblock \emph{Scientometrics}, 121\penalty0 (1):\penalty0 555--594, 2019.
\newblock \doi{10.1007/s11192-019-03205-w}.

\bibitem[Feliciani et~al.(2022)Feliciani, Morreau, Luo, Lucas, and Shankar]{feliciani2022designing}
Feliciani, T., Morreau, M., Luo, J., Lucas, P., and Shankar, K.
\newblock Designing grant-review panels for better funding decisions: Lessons from an empirically calibrated simulation model.
\newblock \emph{Research Policy}, 51\penalty0 (4):\penalty0 104467, 2022.
\newblock \doi{10.1016/j.respol.2021.104467}.

\bibitem[{Ferrari Dacrema} et~al.(2019){Ferrari Dacrema}, Cremonesi, and Jannach]{dacrema2019progress}
{Ferrari Dacrema}, M., Cremonesi, P., and Jannach, D.
\newblock Are we really making much progress? {A} worrying analysis of recent neural recommendation approaches.
\newblock In \emph{Proceedings of the 13th {ACM} Conference on Recommender Systems}, pp.\  101--109, 2019.

\bibitem[Forscher et~al.(2019)Forscher, Brauer, Azevedo, Cox, and Devine]{forscher2019many}
Forscher, P.~S., Brauer, M., Azevedo, F., Cox, W. T.~L., and Devine, P.~G.
\newblock How many reviewers are required to obtain reliable evaluations of {NIH} {R01} grant proposals?
\newblock PsyArXiv preprint, 2019.

\bibitem[Fran{\c{c}}ois(2015)]{francois2015arbitrariness}
Fran{\c{c}}ois, O.
\newblock Arbitrariness of peer review: A {B}ayesian analysis of the {NIPS} experiment.
\newblock \emph{arXiv preprint arXiv:1507.06411}, 2015.

\bibitem[Frank(2016)]{frank2016success}
Frank, R.~H.
\newblock \emph{Success and Luck: Good Fortune and the Myth of Meritocracy}.
\newblock Princeton University Press, Princeton, NJ, 2016.
\newblock \doi{10.1515/9781400880270}.

\bibitem[Gallo et~al.(2023)Gallo, Pearce, Lee, and Erosheva]{gallo2023score}
Gallo, S.~A., Pearce, M., Lee, C.~J., and Erosheva, E.~A.
\newblock A new approach to grant review assessments: Score, then rank.
\newblock \emph{Research Integrity and Peer Review}, 8:\penalty0 10, 2023.
\newblock \doi{10.1186/s41073-023-00131-7}.

\bibitem[Galton(1886)]{galton1886regression}
Galton, F.
\newblock Regression towards mediocrity in hereditary stature.
\newblock \emph{The Journal of the Anthropological Institute of Great Britain and Ireland}, 15:\penalty0 246--263, 1886.
\newblock \doi{10.2307/2841583}.

\bibitem[Gingras \& Wallace(2010)Gingras and Wallace]{gingras2010why}
Gingras, Y. and Wallace, M.~L.
\newblock Why it has become more difficult to predict {N}obel {P}rize winners: A bibliometric analysis of nominees and winners of the chemistry and physics prizes (1901--2007).
\newblock \emph{Scientometrics}, 82\penalty0 (2):\penalty0 401--412, 2010.
\newblock \doi{10.1007/s11192-009-0035-9}.

\bibitem[Goldberg et~al.(2025)Goldberg, Fanti, and Shah]{goldberg2025principled}
Goldberg, A., Fanti, G., and Shah, N.~B.
\newblock A principled approach to randomized selection under uncertainty: Applications to peer review and grant funding.
\newblock In \emph{Advances in Neural Information Processing Systems}, volume~38, pp.\  61539--61572, 2025.
\newblock \doi{10.52202/085713-1848}.

\bibitem[Goldstein \& Spiegelhalter(1996)Goldstein and Spiegelhalter]{goldstein1996league}
Goldstein, H. and Spiegelhalter, D.~J.
\newblock League tables and their limitations: Statistical issues in comparisons of institutional performance.
\newblock \emph{Journal of the Royal Statistical Society. Series A (Statistics in Society)}, 159\penalty0 (3):\penalty0 385--443, 1996.
\newblock \doi{10.2307/2983325}.

\bibitem[Gonz{\'a}lez-M{\'a}rquez \& Kobak(2024)Gonz{\'a}lez-M{\'a}rquez and Kobak]{berenslab_iclr}
Gonz{\'a}lez-M{\'a}rquez, R. and Kobak, D.
\newblock Learning representations of learning representations.
\newblock In \emph{Data-centric Machine Learning Research (DMLR) Workshop at ICLR 2024}, 2024.
\newblock arXiv:2404.08403. ICLR dataset version 24v2, \url{https://github.com/berenslab/iclr-dataset}.

\bibitem[Gu \& Koenker(2023)Gu and Koenker]{gu2023invidious}
Gu, J. and Koenker, R.
\newblock Invidious comparisons: Ranking and selection as compound decisions.
\newblock \emph{Econometrica}, 91\penalty0 (1):\penalty0 1--41, 2023.
\newblock \doi{10.3982/ECTA19304}.

\bibitem[Hall \& Miller(2010)Hall and Miller]{hall2010modeling}
Hall, P. and Miller, H.
\newblock Modeling the variability of rankings.
\newblock \emph{The Annals of Statistics}, 38\penalty0 (5):\penalty0 2652--2677, 2010.
\newblock \doi{10.1214/10-AOS794}.

\bibitem[Harrison \& March(1984)Harrison and March]{harrison1984decision}
Harrison, J.~R. and March, J.~G.
\newblock Decision making and postdecision surprises.
\newblock \emph{Administrative Science Quarterly}, 29\penalty0 (1):\penalty0 26--42, 1984.
\newblock \doi{10.2307/2393078}.

\bibitem[Heyard et~al.(2022)Heyard, Ott, Salanti, and Egger]{heyard2022rethinking}
Heyard, R., Ott, M., Salanti, G., and Egger, M.
\newblock Rethinking the funding line at the {Swiss National Science Foundation}: {B}ayesian ranking and lottery.
\newblock \emph{Statistics and Public Policy}, 9\penalty0 (1):\penalty0 110--121, 2022.
\newblock \doi{10.1080/2330443X.2022.2086190}.

\bibitem[Hodgson(1997)]{hodgson1997reliable}
Hodgson, C.
\newblock How reliable is peer review? {A}n examination of operating grant proposals simultaneously submitted to two similar peer review systems.
\newblock \emph{Journal of Clinical Epidemiology}, 50\penalty0 (11):\penalty0 1189--1195, 1997.
\newblock \doi{10.1016/S0895-4356(97)00167-4}.

\bibitem[Huang(2026)]{huang2026review}
Huang, F.
\newblock The review lottery: Benchmarking an observational estimator of peer-review noise ({ICLR} 2017--2025).
\newblock \emph{arXiv preprint arXiv:2610.06591}, 2026.

\bibitem[Huang et~al.(2026)Huang, Mairal, Paquette, Su, Wilson, and Kamath]{icml2027policies}
Huang, F., Mairal, J., Paquette, C., Su, W., Wilson, A.~G., and Kamath, G.
\newblock New peer review policies for {ICML} 2027.
\newblock \url{https://blog.icml.cc/2026/11/24/new-peer-review-policies-for-icml-2027/}, 2026.
\newblock ICML Blog, 24 November 2026.

\bibitem[{ICLR}(2026)]{iclr_factsheets}
{ICLR}.
\newblock {ICLR} fact sheets, press releases and retrospectives, 2017--2026.
\newblock \url{https://iclr.cc}, 2026.
\newblock See data/venues.csv for the page behind each number.

\bibitem[{ICML}(2026)]{icml_factsheets}
{ICML}.
\newblock {ICML} conference books, fact sheets, program chair posts and reports, 2015--2026.
\newblock \url{https://icml.cc}, 2026.
\newblock The page behind each submission count is listed in data/venues.csv of this paper's code repository; the ICML 2014, 2019--2022, 2024 and 2025 counts come from CS Conf Stats.

\bibitem[Kaplan et~al.(2008)Kaplan, Lacetera, and Kaplan]{kaplan2008sample}
Kaplan, D., Lacetera, N., and Kaplan, C.
\newblock Sample size and precision in {NIH} peer review.
\newblock \emph{PLoS ONE}, 3\penalty0 (7):\penalty0 e2761, 2008.
\newblock \doi{10.1371/journal.pone.0002761}.

\bibitem[Kapoor \& Narayanan(2023)Kapoor and Narayanan]{kapoor2023leakage}
Kapoor, S. and Narayanan, A.
\newblock Leakage and the reproducibility crisis in machine-learning-based science.
\newblock \emph{Patterns}, 4\penalty0 (9):\penalty0 100804, 2023.

\bibitem[Kelley(1927)]{kelley1927interpretation}
Kelley, T.~L.
\newblock \emph{Interpretation of Educational Measurements}.
\newblock World Book Company, Yonkers-on-Hudson, NY, 1927.

\bibitem[Kim et~al.(2025)Kim, Lee, and Lee]{kim2025position}
Kim, J., Lee, Y., and Lee, S.
\newblock Position: The {AI} conference peer review crisis demands author feedback and reviewer rewards.
\newblock In \emph{Proceedings of the 42nd International Conference on Machine Learning}, volume 267 of \emph{Proceedings of Machine Learning Research}, pp.\  81634--81651. PMLR, 2025.

\bibitem[Klaus \& {del {\'A}lamo}(2018)Klaus and {del {\'A}lamo}]{klaus2018talent}
Klaus, B. and {del {\'A}lamo}, D.
\newblock Talent identification at the limits of peer review: An analysis of the {EMBO} postdoctoral fellowships selection process.
\newblock \emph{bioRxiv preprint}, 2018.
\newblock \doi{10.1101/481655}.

\bibitem[Kumar et~al.(2024)Kumar, Jin, Mokhtarian, Guo, Chen, Sachan, and Sch{\"o}lkopf]{agrawal2024causalcite}
Kumar, I., Jin, Z., Mokhtarian, E., Guo, S., Chen, Y., Sachan, M., and Sch{\"o}lkopf, B.
\newblock {CausalCite}: A causal formulation of paper citations.
\newblock In \emph{Findings of the Association for Computational Linguistics: ACL 2024}, pp.\  8395--8410. Association for Computational Linguistics, 2024.
\newblock \doi{10.18653/v1/2024.findings-acl.497}.

\bibitem[Latona et~al.(2024)Latona, {Horta Ribeiro}, Davidson, Veselovsky, and West]{latona2024lottery}
Latona, G.~R., {Horta Ribeiro}, M., Davidson, T.~R., Veselovsky, V., and West, R.
\newblock The {AI} review lottery: Widespread {AI}-assisted peer reviews boost paper scores and acceptance rates.
\newblock \emph{arXiv preprint arXiv:2405.02150}, 2024.
\newblock \doi{10.48550/arXiv.2405.02150}.

\bibitem[Lawrence(2014)]{lawrence2014nips}
Lawrence, N.~D.
\newblock The {NIPS} experiment.
\newblock \url{https://inverseprobability.com/2014/12/16/the-nips-experiment}, 2014.
\newblock Blog post, 16 December 2014.

\bibitem[Ledford \& Tawn(1996)Ledford and Tawn]{ledford1996near}
Ledford, A.~W. and Tawn, J.~A.
\newblock Statistics for near independence in multivariate extreme values.
\newblock \emph{Biometrika}, 83\penalty0 (1):\penalty0 169--187, 1996.
\newblock \doi{10.1093/biomet/83.1.169}.

\bibitem[Li \& Agha(2015)Li and Agha]{li2015big}
Li, D. and Agha, L.
\newblock Big names or big ideas: Do peer-review panels select the best science proposals?
\newblock \emph{Science}, 348\penalty0 (6233):\penalty0 434--438, 2015.
\newblock \doi{10.1126/science.aaa0185}.

\bibitem[Lin et~al.(2020)Lin, Balcan, Hadsell, and Ranzato]{neurips2020awards}
Lin, H.-T., Balcan, M.-F., Hadsell, R., and Ranzato, M.
\newblock Announcing the {NeurIPS} 2020 award recipients.
\newblock NeurIPS Blog, \url{https://blog.neurips.cc/2020/12/07/announcing-the-neurips-2020-award-recipients/}, 2020.
\newblock Posted 7 December 2020 by the NeurIPS 2020 Program Chairs.

\bibitem[Lindsey(1988)]{lindsey1988assessing}
Lindsey, D.
\newblock Assessing precision in the manuscript review process: A little better than a dice roll.
\newblock \emph{Scientometrics}, 14\penalty0 (1--2):\penalty0 75--82, 1988.
\newblock \doi{10.1007/BF02020243}.

\bibitem[Mayo et~al.(2006)Mayo, Brophy, Goldberg, Klein, Miller, Platt, and Ritchie]{mayo2006peering}
Mayo, N.~E., Brophy, J., Goldberg, M.~S., Klein, M.~B., Miller, S., Platt, R.~W., and Ritchie, J.
\newblock Peering at peer review revealed high degree of chance associated with funding of grant applications.
\newblock \emph{Journal of Clinical Epidemiology}, 59\penalty0 (8):\penalty0 842--848, 2006.
\newblock \doi{10.1016/j.jclinepi.2005.12.007}.

\bibitem[Melis et~al.(2018)Melis, Dyer, and Blunsom]{melis2018state}
Melis, G., Dyer, C., and Blunsom, P.
\newblock On the state of the art of evaluation in neural language models.
\newblock In \emph{International Conference on Learning Representations}, 2018.

\bibitem[Nagaraja \& David(1994)Nagaraja and David]{nagaraja1994concomitants}
Nagaraja, H.~N. and David, H.~A.
\newblock Distribution of the maximum of concomitants of selected order statistics.
\newblock \emph{The Annals of Statistics}, 22\penalty0 (1):\penalty0 478--494, 1994.
\newblock \doi{10.1214/aos/1176325380}.

\bibitem[Neff \& Olden(2006)Neff and Olden]{neff2006peer}
Neff, B.~D. and Olden, J.~D.
\newblock Is peer review a game of chance?
\newblock \emph{BioScience}, 56\penalty0 (4):\penalty0 333--340, 2006.
\newblock \doi{10.1641/0006-3568(2006)56[333:IPRAGO]2.0.CO;2}.

\bibitem[{NeurIPS}(2025)]{neurips_factsheets}
{NeurIPS}.
\newblock {NeurIPS} conference books, program chair slides and posts, press releases and fact sheets, 2014--2025.
\newblock \url{https://neurips.cc}, 2025.
\newblock The page behind each submission count is listed in data/venues.csv of this paper's code repository; the NeurIPS 2018 and 2026 counts come from CS Conf Stats.

\bibitem[{NeurIPS 2026 Communication Chairs}(2026)]{neurips2026mlrc}
{NeurIPS 2026 Communication Chairs}.
\newblock {MLRC} 2026: Reproducibility as an official track at {NeurIPS}.
\newblock NeurIPS Blog, \url{https://blog.neurips.cc/2026/05/04/mlrc-2026-reproducibility-as-an-official-track-at-neurips/}, 2026.
\newblock Posted 4 May 2026.

\bibitem[{Paper Copilot}(2026)]{paperlists}
{Paper Copilot}.
\newblock paperlists: Processed / cleaned data for {Paper Copilot}.
\newblock \url{https://github.com/papercopilot/paperlists}, 2026.
\newblock ICLR 2017--2026 dumps, accessed 2 October 2026.

\bibitem[Patat(2018)]{patat2018peer}
Patat, F.
\newblock Peer review under review---a statistical study on proposal ranking at {ESO}. {Part I}: The pre-meeting phase.
\newblock \emph{Publications of the Astronomical Society of the Pacific}, 130\penalty0 (990):\penalty0 084501, 2018.
\newblock \doi{10.1088/1538-3873/aac463}.

\bibitem[Pier et~al.(2018)Pier, Brauer, Filut, Kaatz, Raclaw, Nathan, Ford, and Carnes]{pier2018low}
Pier, E.~L., Brauer, M., Filut, A., Kaatz, A., Raclaw, J., Nathan, M.~J., Ford, C.~E., and Carnes, M.
\newblock Low agreement among reviewers evaluating the same {NIH} grant applications.
\newblock \emph{Proceedings of the National Academy of Sciences}, 115\penalty0 (12):\penalty0 2952--2957, 2018.
\newblock \doi{10.1073/pnas.1714379115}.

\bibitem[Price(2014)]{price2014nips}
Price, E.
\newblock The {NIPS} experiment.
\newblock \url{http://blog.mrtz.org/2014/12/15/the-nips-experiment.html}, 2014.
\newblock Guest post on Moritz Hardt's blog, 15 December 2014.

\bibitem[Ryvkin \& Ortmann(2008)Ryvkin and Ortmann]{ryvkin2008predictive}
Ryvkin, D. and Ortmann, A.
\newblock The predictive power of three prominent tournament formats.
\newblock \emph{Management Science}, 54\penalty0 (3):\penalty0 492--504, 2008.
\newblock \doi{10.1287/mnsc.1070.0856}.

\bibitem[Schaeffer et~al.(2025)Schaeffer, Kazdan, Denisov-Blanch, Miranda, Gerstgrasser, Zhang, Haupt, Gupta, Obbad, Dodge, Forde, Orabona, Koyejo, and Donoho]{schaeffer2025refutations}
Schaeffer, R., Kazdan, J., Denisov-Blanch, Y., Miranda, B., Gerstgrasser, M., Zhang, S., Haupt, A., Gupta, I., Obbad, E., Dodge, J., Forde, J., Orabona, F., Koyejo, S., and Donoho, D.
\newblock Position: Machine learning conferences should establish a ``refutations and critiques'' track.
\newblock In \emph{Advances in Neural Information Processing Systems}, volume~38, pp.\  111338--111374, 2025.
\newblock \doi{10.52202/085713-3359}.

\bibitem[Shah et~al.(2018)Shah, Tabibian, Muandet, Guyon, and {von Luxburg}]{shah2018design}
Shah, N.~B., Tabibian, B., Muandet, K., Guyon, I., and {von Luxburg}, U.
\newblock Design and analysis of the {NIPS} 2016 review process.
\newblock \emph{Journal of Machine Learning Research}, 19\penalty0 (49):\penalty0 1--34, 2018.

\bibitem[Sibuya(1960)]{sibuya1960bivariate}
Sibuya, M.
\newblock Bivariate extreme statistics, {I}.
\newblock \emph{Annals of the Institute of Statistical Mathematics}, 11\penalty0 (3):\penalty0 195--210, 1960.
\newblock \doi{10.1007/BF01682329}.

\bibitem[Smith \& Winkler(2006)Smith and Winkler]{smith2006optimizer}
Smith, J.~E. and Winkler, R.~L.
\newblock The optimizer's curse: Skepticism and postdecision surprise in decision analysis.
\newblock \emph{Management Science}, 52\penalty0 (3):\penalty0 311--322, 2006.
\newblock \doi{10.1287/mnsc.1050.0451}.

\bibitem[Snell(2015)]{snell2015menage}
Snell, R.~R.
\newblock Menage a quoi? {O}ptimal number of peer reviewers.
\newblock \emph{PLoS ONE}, 10\penalty0 (4):\penalty0 e0120838, 2015.
\newblock \doi{10.1371/journal.pone.0120838}.

\bibitem[Stinchcombe \& Ofshe(1986)Stinchcombe and Ofshe]{stinchcombe1986journal}
Stinchcombe, A.~L. and Ofshe, R.
\newblock On journal editing as a probabilistic process.
\newblock In \emph{Stratification and Organization: Selected Papers}, pp.\  333--336. Cambridge University Press, Cambridge, 1986.
\newblock \doi{10.1017/CBO9780511570759.017}.
\newblock Originally published in \emph{The American Sociologist} 4(2):116--117, 1969.

\bibitem[Su et~al.(2026)Su, Zhang, Collina, Yan, Li, Cho, Fan, Roth, and Su]{su2026icml}
Su, B., Zhang, J., Collina, N., Yan, Y., Li, D., Cho, K., Fan, J., Roth, A., and Su, W.
\newblock The {ICML} 2023 ranking experiment: Examining author self-assessment in {ML}/{AI} peer review.
\newblock \emph{Journal of the American Statistical Association}, 121\penalty0 (554):\penalty0 839--850, 2026.
\newblock \doi{10.1080/01621459.2025.2510006}.

\bibitem[Taylor \& Russell(1939)Taylor and Russell]{taylor1939relationship}
Taylor, H.~C. and Russell, J.~T.
\newblock The relationship of validity coefficients to the practical effectiveness of tests in selection: Discussion and tables.
\newblock \emph{Journal of Applied Psychology}, 23\penalty0 (5):\penalty0 565--578, 1939.
\newblock \doi{10.1037/h0057079}.

\bibitem[Tran et~al.(2020)Tran, Valtchanov, Ganapathy, Feng, Slud, Goldblum, and Goldstein]{tran2020open}
Tran, D., Valtchanov, A., Ganapathy, K., Feng, R., Slud, E., Goldblum, M., and Goldstein, T.
\newblock An open review of {OpenReview}: A critical analysis of the machine learning conference review process.
\newblock \emph{arXiv preprint arXiv:2010.05137}, 2020.

\bibitem[{van den Besselaar} \& Sandstr{\"o}m(2015){van den Besselaar} and Sandstr{\"o}m]{vandenbesselaar2015early}
{van den Besselaar}, P. and Sandstr{\"o}m, U.
\newblock Early career grants, performance, and careers: A study on predictive validity of grant decisions.
\newblock \emph{Journal of Informetrics}, 9\penalty0 (4):\penalty0 826--838, 2015.
\newblock \doi{10.1016/j.joi.2015.07.011}.

\bibitem[Wainer et~al.(2015)Wainer, Eckmann, and Rocha]{wainer2015peer}
Wainer, J., Eckmann, M., and Rocha, A.
\newblock Peer-selected ``best papers''---are they really that ``good''?
\newblock \emph{PLoS ONE}, 10\penalty0 (3):\penalty0 e0118446, 2015.
\newblock \doi{10.1371/journal.pone.0118446}.

\bibitem[Wen et~al.(2026)Wen, Su, Collina, Deng, and Su]{wen2026recommending}
Wen, G.~G., Su, B., Collina, N., Deng, Z., and Su, W.
\newblock Recommending best paper awards for {ML}/{AI} conferences via the isotonic mechanism.
\newblock \emph{arXiv preprint arXiv:2601.15249}, 2026.

\bibitem[Xu(2026)]{csconfstats}
Xu, X.
\newblock {CS Conf Stats}: Computer science conference acceptance rates.
\newblock \url{https://csconfstats.xoveexu.com/conferences/}, 2026.
\newblock Secondary aggregator; source of the submission counts for which no conference document was found: NeurIPS 2018 and 2026, ICML 2014, 2019--2022, 2024 and 2025, and ICLR 2017--2020; accessed 2 October 2026.

\bibitem[Yeo \& David(1984)Yeo and David]{yeo1984selection}
Yeo, W.~B. and David, H.~A.
\newblock Selection through an associated characteristic, with applications to the random effects model.
\newblock \emph{Journal of the American Statistical Association}, 79\penalty0 (386):\penalty0 399--405, 1984.
\newblock \doi{10.1080/01621459.1984.10478063}.

\bibitem[Zhang et~al.(2022)Zhang, Yu, Schoenebeck, and Kempe]{zhang2022system}
Zhang, Y., Yu, F.-Y., Schoenebeck, G., and Kempe, D.
\newblock A system-level analysis of conference peer review.
\newblock In \emph{Proceedings of the 23rd ACM Conference on Economics and Computation}, pp.\  1041--1080. ACM, 2022.
\newblock \doi{10.1145/3490486.3538235}.

\bibitem[Z{\"o}llner \& Pritchard(2007)Z{\"o}llner and Pritchard]{zollner2007overcoming}
Z{\"o}llner, S. and Pritchard, J.~K.
\newblock Overcoming the winner's curse: Estimating penetrance parameters from case-control data.
\newblock \emph{The American Journal of Human Genetics}, 80\penalty0 (4):\penalty0 605--615, 2007.
\newblock \doi{10.1086/512821}.

\end{thebibliography}
\bibliographystyle{icml2027}

\newpage
\appendix
\onecolumn
\section{Related Work}\label{app:related}

\textbf{Two field experiments reviewed the same papers twice, and both times an accepted paper's chance of being accepted again was a coin toss.} NeurIPS 2014 sent a tenth of its submissions to two independent program committees, and NeurIPS 2021 repeated the design with 882 papers, 764 decided by both committees \citep{lawrence2014nips,cortes2021inconsistency,beygelzimer2023neurips}. Both times each committee rejected about half of the papers the other accepted (Table~\ref{tab:experiments}; see also the Bayesian reanalysis of 2014 by \citealp{francois2015arbitrariness}). Only NeurIPS 2021 duplicated award decisions: the committees' Spotlight or Better sets of 29 and 25 papers shared 3.

\begin{table}[!htbp]
\centering
\small
\caption{\textbf{Each Committee Rejected About Half of the Other's Accepted or Better Papers, and the NeurIPS 2021 Committees Shared Only 3 Spotlight or Better Papers.} In each experiment, two independent committees decided the same papers. Each indented row splits the row above it by the other committee's decision; percentages are of the row above.}
\label{tab:experiments}
\setlength{\tabcolsep}{3pt}
\begin{tabular}{lrrrr}
\toprule
 & \multicolumn{2}{c}{NeurIPS 2014} & \multicolumn{2}{c}{NeurIPS 2021} \\
\cmidrule(lr){2-3}\cmidrule(lr){4-5}
 & Committee 1 & Committee 2 & Committee 1 & Committee 2 \\
\midrule
Submissions to the conference & \multicolumn{2}{c}{1,678} & \multicolumn{2}{c}{9,122} \\
Papers both committees decided & \multicolumn{2}{c}{166} & \multicolumn{2}{c}{764} \\
\addlinespace
Papers this committee accepted & 43 & 44 & 206 & 195 \\
\quad also accepted by the other committee & 22 (51\%) & 22 (50\%) & 99 (48\%) & 99 (51\%) \\
\quad rejected by the other committee & 21 (49\%) & 22 (50\%) & 107 (52\%) & 96 (49\%) \\
\addlinespace
Papers this committee gave an Oral or a Spotlight & \multicolumn{2}{c}{not reported} & 29 & 25 \\
\quad given an Oral or a Spotlight by the other too & & & 3 (10\%) & 3 (12\%) \\
\quad made Accepted (no award) by the other & & & 13 (45\%) & 9 (36\%) \\
\quad rejected by the other & & & 13 (45\%) & 13 (52\%) \\
\addlinespace
Papers this committee gave an Oral & \multicolumn{2}{c}{not reported} & 4 & 2 \\
\quad given an Oral or a Spotlight by the other too & & & 0 & 0 \\
\quad made Accepted (no award) by the other & & & 4 & 2 \\
\bottomrule
\end{tabular}
\end{table}

\textbf{Other studies measured consistency only at the acceptance or funding line.} Second reviews simulated from ICLR's public reviews accept an accepted paper again 66\% to 75\% of the time \citep{tran2020open} and reject 31\% to 48\% of the accepted papers when each simulated committee has two reviewers \citep{huang2026review}. Two grant agencies' scores for the same proposals correlated at 0.59 \citep{hodgson1997reliable}, within our calibration range of $\rho^2=0.44$ to 0.71, and a model of review at the European Southern Observatory puts the overlap of two panels' top quartiles near one half \citep{patat2018peer}, close to our 48\% for Accepted or Better. Referees agree little across fields \citep{cole1981chance,cicchetti1991reliability,bornmann2010reliability}, which under high selectivity makes acceptance partly chance \citep{stinchcombe1986journal,lindsey1988assessing}. Which reviewers a paper draws may matter too: \citet{latona2024lottery} allege, from an AI-text detector, that at least 15.8\% of ICLR 2024 reviews were AI-assisted, and that these reviews scored papers higher and raised the acceptance of borderline submissions. Our model is agnostic to how reviews are written: any effect of which reviewers a paper draws enters it as reviewer noise. No experiment has asked how agreement on a tier of constant number changes as submissions grow.

\textbf{Across science, review tells good work from poor far better than the best from the good.} At NeurIPS 2014 the scores of rejected papers weakly predicted their later citations but those of accepted papers did not \citep{cortes2021inconsistency}, and grant referees agree more on what to reject than on what to fund \citep{cicchetti1991reliability}. Reviewers in study sections that replicated NIH review showed no agreement on 25 applications whose projects NIH had funded \citep{pier2018low}, and reliability within the top of the score range is often near zero even where it exceeds 0.6 over the full range \citep{erosheva2021zero}: near the top, true differences between candidates are small next to the noise of review. With a different pair of reviewers, even a grant competition's top-rated projects could have missed funding \citep{mayo2006peering}. Near the top, scores also predict later grant productivity and careers poorly \citep{fang2016percentile,klaus2018talent,vandenbesselaar2015early}, although across all funded grants better scores do predict more output \citep{li2015big}.

\textbf{Awards go to good work, but seldom to the most influential.} Computer science Best Papers out-cite their conference's other papers with probability 0.72 to 0.78, but only half are in its most-cited tenth \citep{wainer2015peer}; economics journal prizes rarely go to the paper later cited most \citep{coupe2013peer}; and at ten AI conferences causal impact tracks test-of-time awards more closely than Best Papers \citep{agrawal2024causalcite}. As physics and chemistry grew, Nobel laureates, once often among their field's most-cited authors, mostly ranked below its 500 most cited after the 1970s \citep{gingras2010why}.

\textbf{The mechanism, regression to the mean, is old; how fast it acts as submissions grow is new.} An item chosen for an extreme noisy score regresses toward the mean when measured again \citep{kelley1927interpretation}, the effect \citet{galton1886regression} first found in heredity and the one behind the winner's curse \citep{capen1971competitive,zollner2007overcoming}, the optimizer's curse \citep{smith2006optimizer} and selection bias in inference \citep{efron2011tweedie,andrews2024inference}, and it grows with the number of alternatives \citep{harrison1984decision}, here submissions. With continuous Gaussian scores, a second review's scores for the first review's top papers are concomitants of order statistics, whose limit law and small-sample rank distribution are known \citep{david1974asymptotic,david1977rank,yeo1984selection,nagaraja1994concomitants,david2003order}. The chance that a second review ranks one of the Best Papers among its first $M$ vanishes as $N$ grows, for any constant $M$, because the extremes of two correlated Gaussians become independent \citep{sibuya1960bivariate}; with continuous scores it decays as a power law set by their coefficient of tail dependence \citep{ledford1996near,coles1999dependence} (Appendix~\ref{app:computation}).

\textbf{In rankings and contests too, whether the best come out on top depends on the number of candidates, the noise and the spread of quality.} So it is for noisy rankings \citep{goldstein1996league,hall2010modeling,gu2023invidious} and tournaments \citep{ryvkin2008predictive}, and in a large contest a small weight on luck makes the winner usually not the most skilled entrant \citep{frank2016success}. Ranking-and-selection procedures choose how many observations per item give a specified probability of selecting the best item when it leads by a given margin \citep{bechhofer1954single}; peer review instead holds a few reviews per paper while $N$ grows and the margin at the top shrinks.

\textbf{Models of review mostly study acceptance and are seldom tested against data; ours is calibrated to the two experiments and tested on award decisions.} Simulation models seldom calibrate their parameters or test predictions \citep{feliciani2019scoping}, and most concern only acceptance \citep{neff2006peer,esarey2017does,zhang2022system}; the few calibrated ones study grant panels \citep{feliciani2022designing} and ICLR's acceptance line \citep{huang2026review}. A game-theoretic model of systems conferences assumes Zipf-distributed merit \citep{anderson2009conference}, so the best papers stand far apart; in our variants such quality makes a second review kinder to the Best Papers, but the NeurIPS 2021 awards reject it (Section~\ref{sec:sure}).

\textbf{Proposed remedies add reviewers or change the decision made after the reviews; more reviewers alone cannot repair the awards.} Growth strains ML review \citep{shah2018design,kim2025position}, and the usual remedy is more reviewers per submission \citep{kaplan2008sample,snell2015menage,forscher2019many}. Yet in a simulation of ICLR 2020, going from 2 to 5 reviewers gained little, because area chairs add noise that more reviews do not average away \citep{tran2020open}; in our model that noise is the chairs' call $\eta$. Other remedies change the decision itself: rankings that break ties among top scores \citep{gallo2023score}, authors' rankings of their own papers \citep{su2026icml}, also proposed for Best Papers \citep{wen2026recommending}, and lotteries among candidates that cannot be separated \citep{fang2016lottery,heyard2022rethinking,goldberg2025principled}. Award committees read only a shortlist, which at NeurIPS 2020 began as the 30 top-scored submissions \citep{neurips2020awards}: a constant number, which in our model a second review reproduces ever less as submissions grow.

\section{Best Papers Do Not Grow}\label{app:bestpapers}

\begin{table}[!htbp]
\centering
\small
\caption{\textbf{NeurIPS's Best Papers Do Not Grow with Submissions.} Best Papers are the main-track papers given the conference's top paper award, the ``Best Paper'' or ``Outstanding Paper'' award; runners-up, honorable mentions and awards in other categories are not counted. Their fitted exponent cannot be told from zero. The model's three Best Papers lie between the median and the mean.}
\label{tab:bestpapers}
\begin{tabular}{lrr}
\toprule
Year & Submissions & Best Papers \\
\midrule
2014 & 1,678 & 2 \\
2015 & 1,838 & 2 \\
2016 & 2,403 & 1 \\
2017 & 3,240 & 3 \\
2018 & 4,856 & 4 \\
2019 & 6,743 & 1 \\
2020 & 9,467 & 3 \\
2021 & 9,122 & 6 \\
2022 & 9,634 & 13 \\
2023 & 12,343 & 2 \\
2024 & 15,671 & 2 \\
2025 & 21,575 & 3 \\
\midrule
Median & & 2.5 \\
Mean & & 3.5 \\
\bottomrule
\end{tabular}
\end{table}

\textbf{Two or four Best Papers scale as three do.} From 1,000 to 100,000 submissions, two Best Papers instead of three lower the chance of Best Papers again by 23\% to 30\% and four raise it by 20\% to 35\%, but all three counts fall as power laws with nearly the same exponent: 0.78, 0.77 and 0.75 for two, three and four Best Papers, each $\pm0.02$.

\section{Validation and Robustness}\label{app:robustness}

\subsection{The Model Predicts ICLR's Split-Half Decisions}\label{app:iclr}

\textbf{Fitted only to how well the two halves' scores correlate, the model predicts how often their decisions agree.} For each of ICLR 2021 to 2025 we split the reviews \citep{paperlists} of each decided paper with at least four reviews into two halves of two, each accepting its top papers as one review of the conference would. The model uses that year's score form with two reviews per half, quality with the mean and spread of that year's scores, reviewer noise fitted to the correlation of the halves' mean scores, and no award step, since a half has no chairs. The top-30 and top-three overlaps, a handful of papers each, scatter on both sides of its prediction (Fig.~\ref{fig:validation}c).

\subsection{Every Quality and Noise Variant Keeps the Best Papers a Lottery}\label{app:variants}

\begin{figure}[!htbp]
\centering
\includegraphics[width=\textwidth]{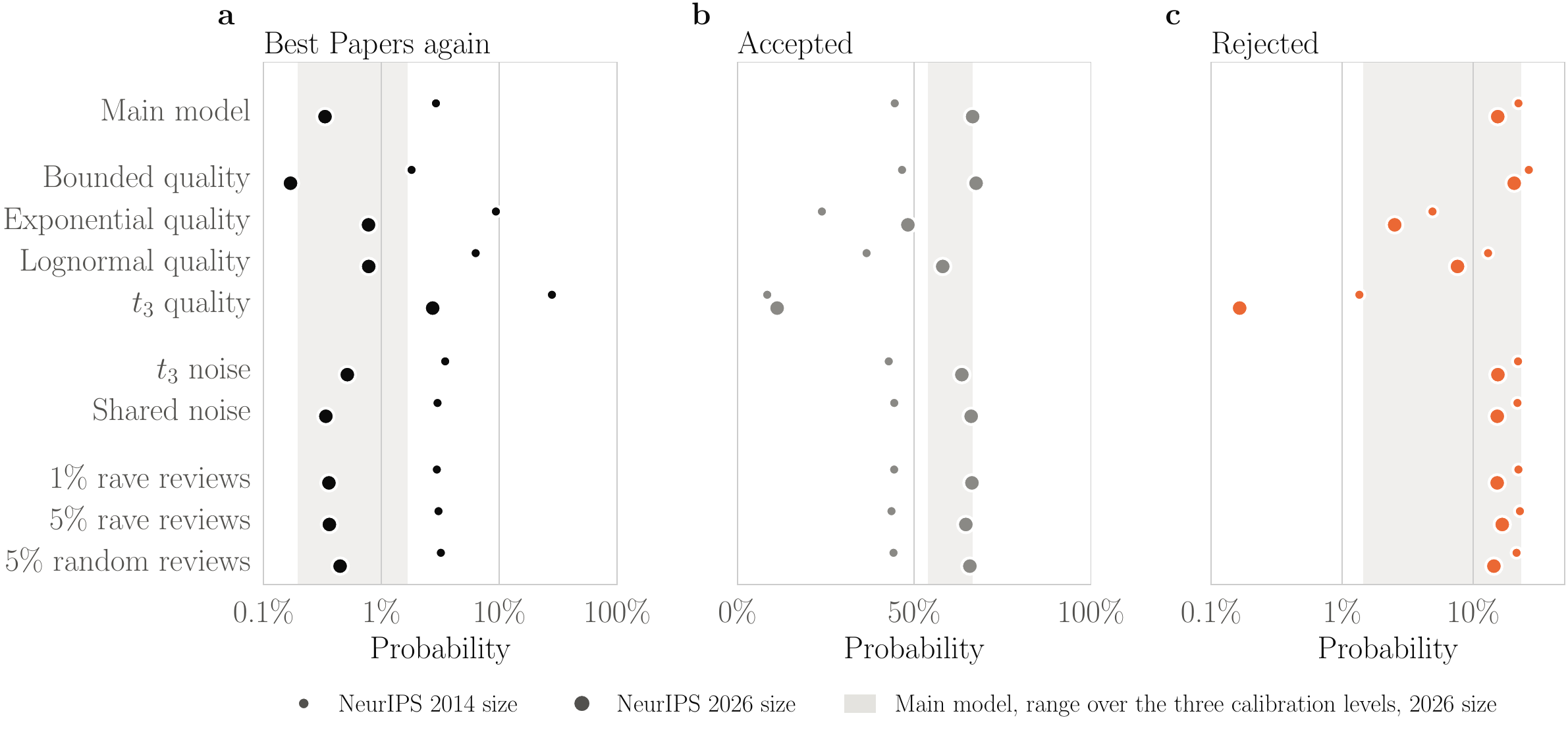}
\caption{\textbf{No Variant Makes the Best Papers Reproducible, and in Every Variant the Chance Falls as Conferences Grow.} Where a second review places the model's Best Papers under each refitted variant; rave reviews give a 10, random ones a random score.}
\label{fig:robustness}
\end{figure}

\textbf{Each variant changes one assumption the acceptance data leave open, and is refitted to the same data.} Four keep the mean and spread of quality but change its Gaussian shape: bounded quality (a symmetric beta distribution on 1 to 10) has no outliers, while exponential, lognormal and $t_3$ quality (Student's $t$, three degrees of freedom) let the best papers stand farther apart, $t_3$ the farthest. Two change the reviewer noise: $t_3$ noise makes a few reviews miss by far more, and shared noise adds one error ($\sigma_u=0.5$) to all of a paper's reviews, such as a shared reaction to its topic, which more reviewers cannot average out. Three add careless reviews that ignore the paper: a 10 in 1\% or 5\% of reviews, or a random score in 5\%.

\textbf{No variant makes the Best Papers reproducible, and in every one the chance of Best Papers again falls as conferences grow.} At NeurIPS 2026 size it is 0.33\% in the main model and 0.17\% (bounded quality) to 2.7\% ($t_3$ quality) across the variants; all others stay inside the main model's range over the three calibration levels, 0.19\% to 1.7\% (Fig.~\ref{fig:robustness}a). Every variant gives it less often at 2026 size than at 2014 size; under $t_3$ quality it falls from 28\% to 2.7\%.

\textbf{Changing the noise barely moves any number, because each variant is refitted to the same disagreement.} With $t_3$ noise, shared noise or careless reviews, the chance of Best Papers again is 0.34\% to 0.51\%, and a second review makes one of the Best Papers Accepted 63\% to 66\% and Rejected 14\% to 17\%, against the main model's 0.33\%, 67\% and 15\%.

\textbf{Only the shape of quality moves where the Best Papers land, and the one shape that moves it qualitatively, $t_3$, is one the NeurIPS 2021 awards reject.} With exponential or lognormal quality a second review makes one of the Best Papers Accepted 48\% and 58\% of the time and Rejected 2.5\% and 7.6\%, against 67\% and 15\% in the main model (Fig.~\ref{fig:robustness}b,c). With $t_3$ quality it makes one of them Oral or Better 60\% of the time, against 7.3\%, and Rejected 0.17\%: the Best Papers remain a lottery, drawn among fewer good papers. But exponential and $t_3$ quality both predict that the two NeurIPS 2021 committees' Spotlight or Better sets share 9 papers, against the 3 observed ($P=0.014$; Section~\ref{sec:award}); lognormal quality predicts 6 ($P=0.11$), and every other variant 4 to 5 ($P=0.31$ to $0.43$; Fig.~\ref{fig:validation}a).

\subsection{No Review Form Changes the Conclusions}\label{sec:scales}

\begin{figure}[!htbp]
\centering
\includegraphics[width=\textwidth]{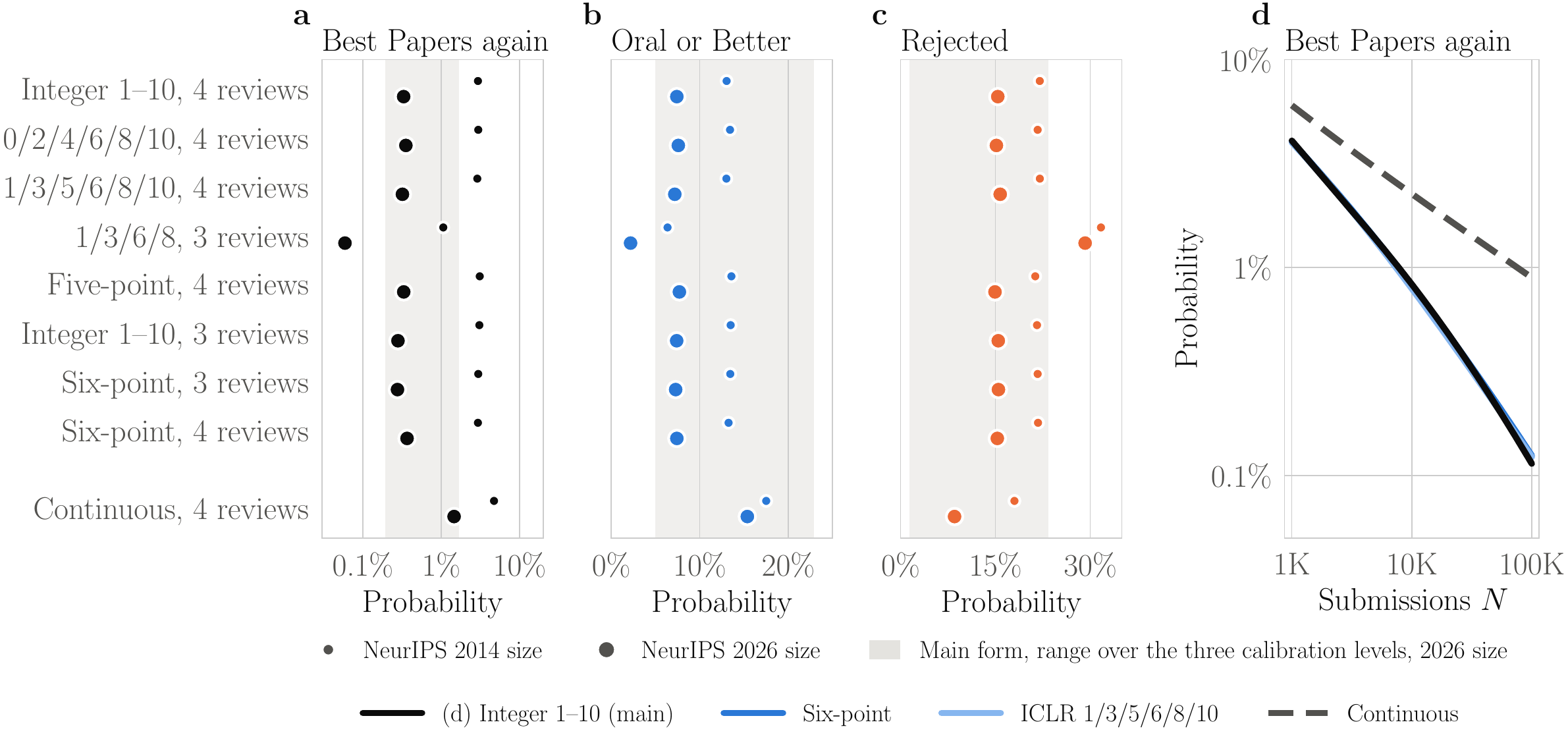}
\caption{\textbf{On Every Review Form, the Best Papers Are Rarely Best Papers Again, and the Chance Falls as Conferences Grow.} Rows: review forms (scale and reviews per paper), each recalibrated to the central disagreement. (a--c) Where a second review places the model's Best Papers at NeurIPS 2014 and 2026 size. (d) Best Papers again against submissions, on four forms with four reviews.}
\label{fig:scales}
\end{figure}

\textbf{No review form changes a conclusion: by setting how many papers tie for the top score, the four-point scale makes the Best Papers more of a lottery and continuous scores less.} We ran the model, recalibrated in the same way, on every form NeurIPS, ICML and ICLR have used, from ICLR 2020's four-point 1/3/6/8 scale to integer scores from 1 to 10, with three or four reviews per paper, and on continuous scores (Fig.~\ref{fig:scales}). At NeurIPS 2026 size every form with five or more points and four reviews gives Best Papers again 0.32\% to 0.37\%, Oral or Better 7.2\% to 7.7\% and Rejected 15\% to 16\%; three reviews instead of four change each by less than a percentage point. ICLR 2020's four points with three reviews give 0.06\%, 2.2\% and 29\%: its top point, 8, takes every judgement of 7 or more, so many papers get it from all three reviewers and the chairs' call alone picks the Best Papers among them. Continuous scores, which never tie, give 1.5\%, 15\% and 8.5\%.

\textbf{On every form the chances fall as submissions grow.} Every form gives Best Papers again less often at NeurIPS 2026 size than at 2014 size (Fig.~\ref{fig:scales}a). From 1,000 to 100,000 submissions the chance falls with exponent 0.75 to 0.77 on the integer 1--10, six-point and ICLR 1/3/5/6/8/10 forms, and 0.41 on continuous scores, also without a floor (Fig.~\ref{fig:scales}d; Appendix~\ref{app:computation}).

\textbf{ICML and ICLR give the same picture.} At their 2026 submissions (23,918 and 19,525) and acceptance rates, a second review accepts one of the Best Papers 85\% of the time at both, and the chance of Best Papers again is 0.40\% and 0.48\%.

\section{Why the NeurIPS 2021 Award Decisions Split}\label{app:reasons}

\textbf{The scores show that the NeurIPS 2021 committees seldom agreed on awards; the public records show why.} Of the experiment's 882 duplicated submissions, 301 have both committees' records public on OpenReview: reviews with final ratings, author responses, discussions, meta-reviews and decisions, with each decision note naming the paper's other copy. In 50 of these pairs at least one committee gave an Oral or a Spotlight, and they hold 53 of the experiment's 54 awards. The pairs and every judgement below are released with the code.

\begin{figure}[!htbp]
\centering
\includegraphics[width=\textwidth]{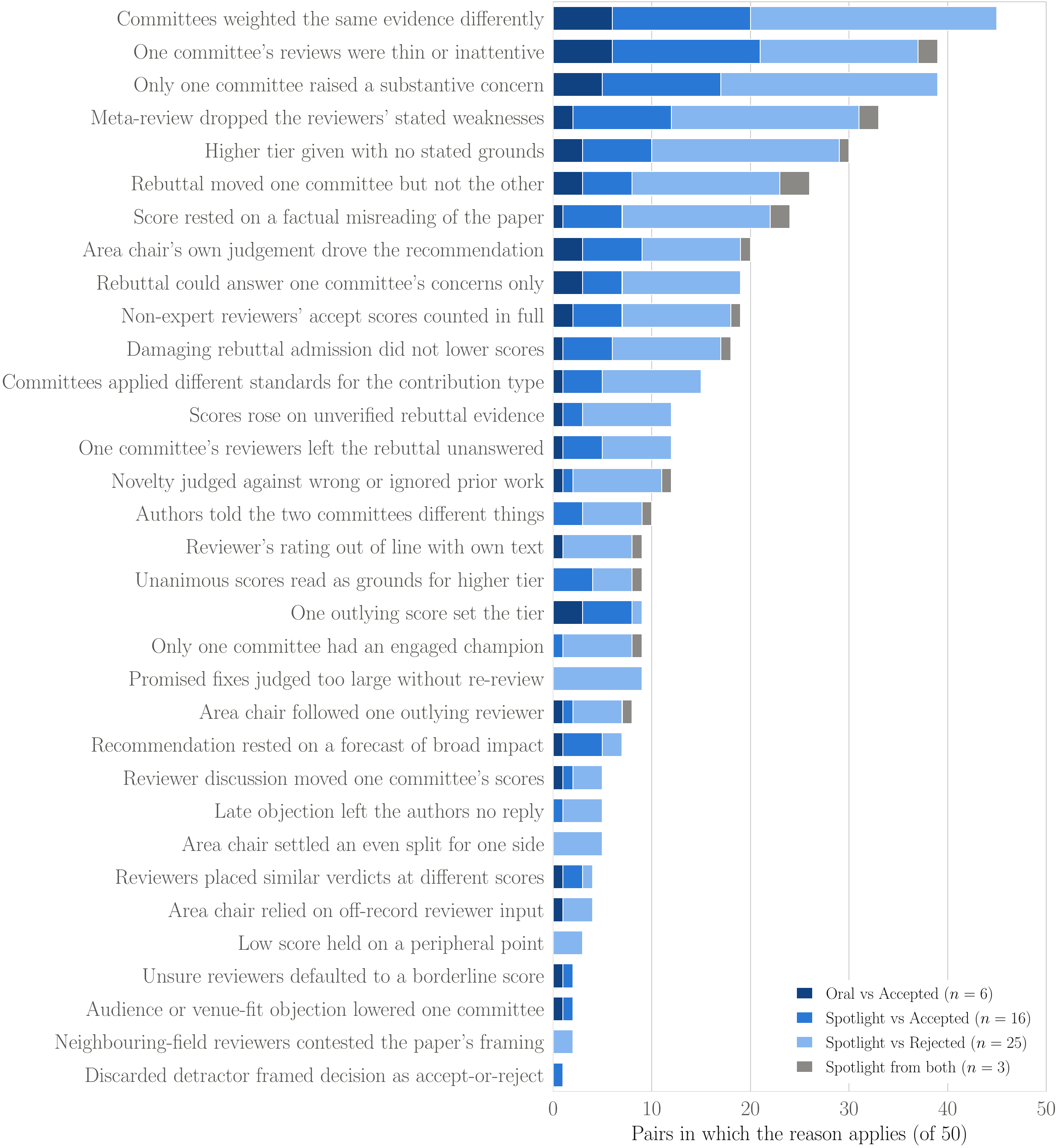}
\caption{\textbf{Most of the 50 NeurIPS 2021 Award Pairs Had Several Reasons, Led by Reviewer Noise and the Area Chair's Own Call.} Each bar counts the pairs, of the 50 in which at least one committee gave an Oral or a Spotlight, in which the language model found that reason. The first three reasons (45, 39 and 39 pairs) are the reviewer noise the model already has; the fourth, fifth and eighth (33, 30 and 20) are the area chair's call above the reviews, which the model represents as the chairs' call (Section~\ref{sec:award}).}
\label{fig:reasons}
\end{figure}

\textbf{A language model read each pair and grew its own list of reasons, so as not to find only the reasons we expected.} Claude Opus 5.5 \citep{anthropic2026opus55} first read both committees' records and the submitted paper and wrote structured notes on each pair, checking every checkable reviewer claim against the paper. It then read the 50 pairs' notes one at a time, marked which reasons in its growing list applied, each with a justification, and added any new reason a pair needed. A reason applies whenever its mechanism is present, so most pairs have several. Each reason was then put to the pairs read before it was created, and reasons naming the same mechanism were merged, leaving 33 (Fig.~\ref{fig:reasons}). A second run that read the pairs in reverse order reproduced 26 of the 33 reasons and agreed with the first run on 83\% of the pair-by-reason judgements.

\textbf{Fitted to how far each committee's awards departed from its scores, the chairs' call predicts how few awards the committees shared.} The fit sees one committee at a time, which leaves the comparison between committees as a test. For a committee that gave $K$ awards, the model's awards are the top $K$ of the award ordering $\bar s+\eta$ over its accepted copies of the 301 pairs, where $\bar s$ is the mean of its reviewers' final ratings. The fitted statistic counts the model's awards inside the committee's own top $K$ by mean rating, summed over both committees: 53 of 53 at $\sigma_\eta=0$, when the awards follow the scores, and fewer as the chairs' call grows. The real awards give 26.2 of 53 (ties averaged over random tie-breaks), which $\sigma_\eta=0.59$ matches (90\% range over 200 bootstrap resamples of the pairs, 0.42 to 0.76). On the real scores this call predicts 3.6 papers in both committees' award sets, against 3 observed and 5.9 at $\sigma_\eta=0$, and 22.4 of the 53 award copies rejected by the other committee, against 25 observed and 20.5 at $\sigma_\eta=0$.

\section{Inflated Papers: Exact Values, Calibration, Detection and Robustness}\label{app:inflated}

\begin{figure}[!htbp]
\centering
\includegraphics[width=\textwidth]{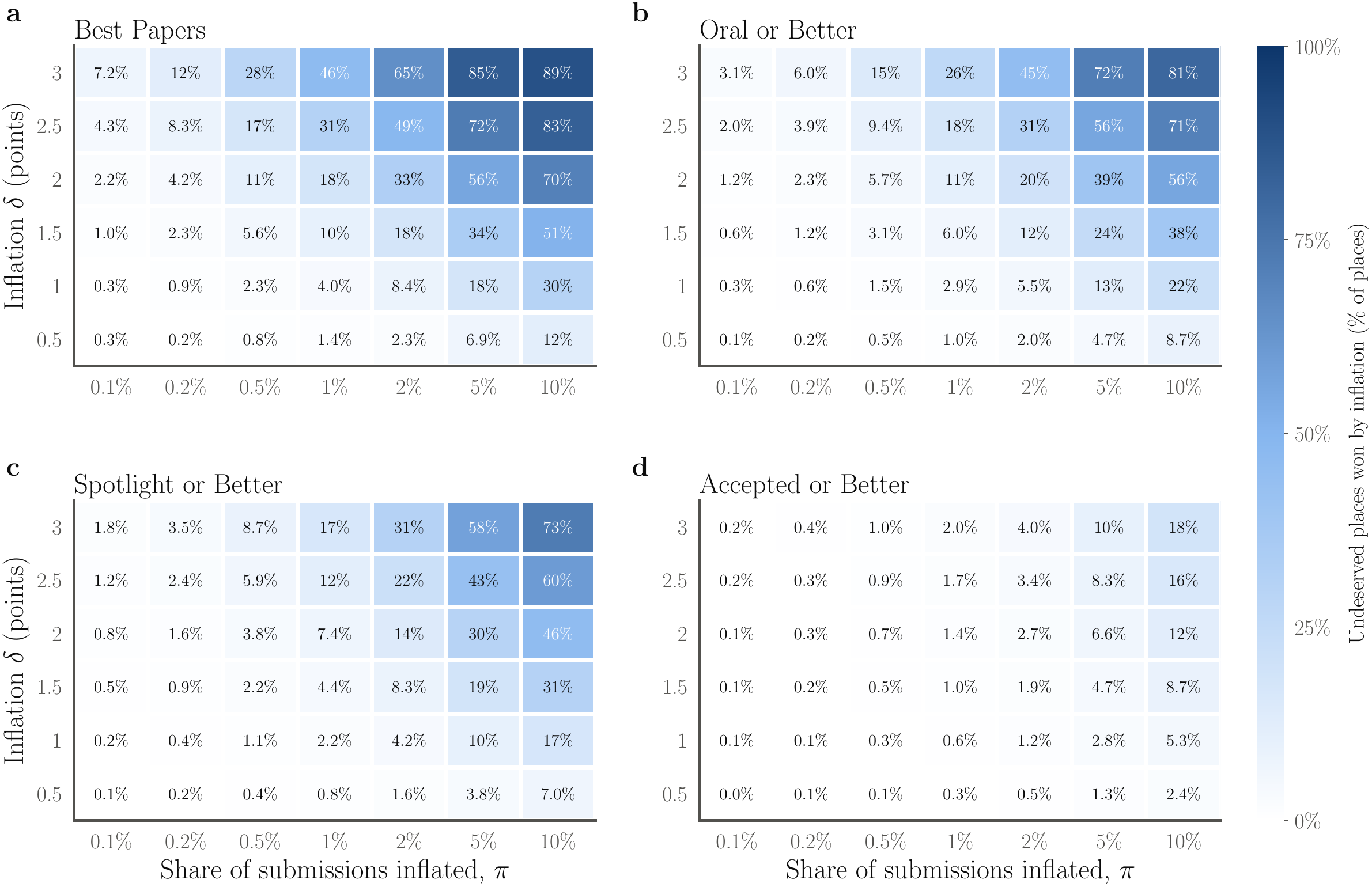}
\caption{\textbf{Inflation Wins Far More Undeserved Places in the Award Tiers than Among the Accepted Papers.} Exact values at NeurIPS 2026, with its own tier sizes: the undeserved places won by inflation as a share of the places in the Best Papers, Oral or Better, Spotlight or Better and Accepted or Better, for each share of submissions inflated, $\pi$, and each inflation, $\delta$, in points of the 1-to-10 scale. A place is won by inflation if its paper would not hold it without its inflation, with the same reviewers and chairs, and undeserved if the paper is not among the group's $K$ best by true quality, for a group of $K$ places.}
\label{fig:inflated}
\end{figure}

\textbf{At NeurIPS 2026's own tier sizes, inflation wins far more undeserved places in the award tiers than among the accepted papers.} Fig.~\ref{fig:inflated} gives the exact values behind the numbers of Section~\ref{sec:inflated}, including inflations of 0.5, 1.5 and 2.5 points. At 1, 2 and 3 points they match Fig.~\ref{fig:inflated_growth} at its dashed line to within 2 percentage points, except in Spotlight or Better: NeurIPS 2026 had 404 places there, fewer than its fitted power law's 685, so inflation wins up to 8 points more of them.

\textbf{Every inflated model keeps what the main model is fitted to.} The inflation adds $\pi(1-\pi)\delta^2$ to the variance of what the reviewers see, so true quality has standard deviation $\sqrt{1.2^2-\pi(1-\pi)\delta^2}$ and mean $5-\pi\delta$, while what the reviewers see keeps the main model's 5 and 1.2. Inflated papers, which both reviews rank highly, also make them agree more, by up to 7 percentage points when a fifth of submissions are inflated by 2.5 points, so at every $\pi$ and $\delta$ the reviewer noise is refitted to NeurIPS 2021's 51\% disagreement. It stays at the main model's 2.35 to 2.36 wherever $\pi\le2\%$, and reaches 2.41 at $\pi=5\%$ and 2.63 at $\pi=10\%$. Figs.~\ref{fig:inflated} and~\ref{fig:inflated_growth} stop at 10\% of submissions and 3 points of inflation, a true 6 presenting as a 9.

\textbf{With continuous scores, inflated papers take over any constant number of papers.} An honest paper's score is Gaussian and an inflated paper's is the same Gaussian shifted by $\delta$, so a paper with score $x$ is inflated with odds $\frac{\pi}{1-\pi}e^{\delta x/\sigma^2-\delta^2/(2\sigma^2)}$, where $\sigma$ is the standard deviation of an honest paper's score. The odds grow without bound in $x$, and the bar of a constant number of papers rises like $\sigma\sqrt{2\ln N}$, so the inflated share of the Best Papers tends to 1 for any $\pi,\delta>0$; a fixed proportion's bar, and with it its share, does not move with $N$. For the top $K$ of $N$ the share is $\frac{N\pi}{K}\int f_I(x)\,P(\mathrm{Bin}(N-1,G(x))\le K-1)\,dx$, where $f_I$ is the inflated papers' density and $G(x)$ the chance that a random paper's score exceeds $x$, and it agrees with simulations with continuous scores. On the 1-to-10 form the rise is slower: at $\pi=1\%$ and $\delta=3$, undeserved places won by inflation are 46\% of NeurIPS 2026's Best Paper places on the main form and 77\% with continuous scores.

\begin{figure}[!htbp]
\centering
\includegraphics[width=\textwidth]{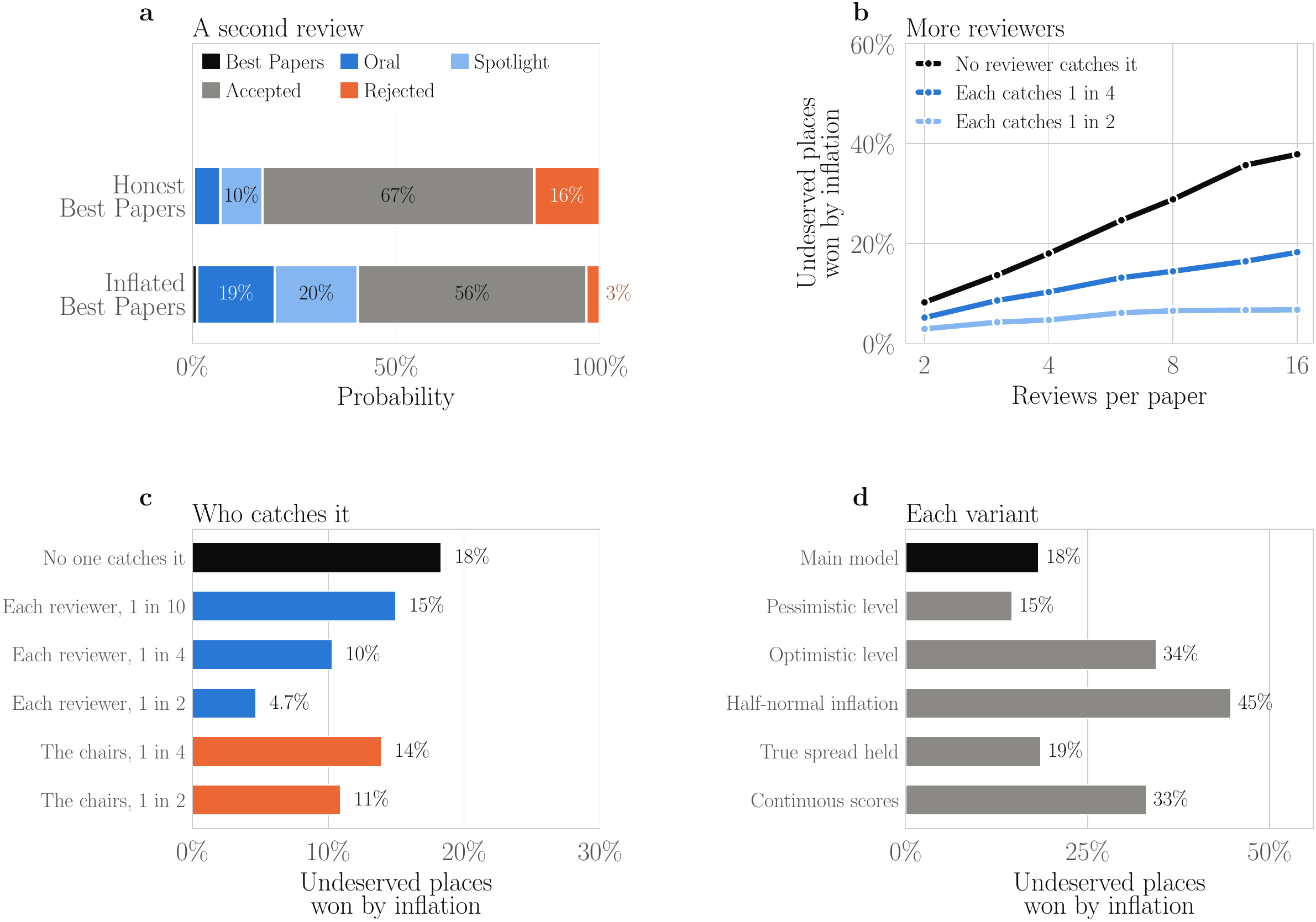}
\caption{\textbf{A Second Review Confirms Inflated Papers, More Reviewers Give Inflation More of the Best Papers, Catching It Takes Places Back, and No Variant Removes the Effect.} At NeurIPS 2026 with 1\% of submissions inflated by 2 points. (a) The tier a second review gives the first review's inflated and honest Best Papers. (b--d) Undeserved places won by inflation, as a share of the Best Paper places: (b) against reviews per paper, when no reviewer catches an inflated paper or each catches it with the probability shown; (c) at four reviews, when each reviewer, or the chairs, catch an inflated paper with the probability shown; (d) under each variant of the model.}
\label{fig:inflated_levers}
\end{figure}

\textbf{More reviewers let inflation win more of the Best Papers; catching it takes places back.} A reviewer who catches an inflated paper scores its true quality; chairs who catch it take the inflation off its award ordering. With no one catching it, undeserved places won by inflation grow from 8.2\% of the Best Paper places with 2 reviews per paper to 18\% with 4 and 38\% with 16 (Fig.~\ref{fig:inflated_levers}b). Reviewers who each catch one inflated paper in four hold it at 10\% with 4 reviews, one in two at 4.7\%; chairs who catch one in two leave 11\% (Fig.~\ref{fig:inflated_levers}c).

\textbf{Inflation buys a paper the chances of a far better one.} At $\pi=1\%$, an honest paper two standard deviations above the mean is one of NeurIPS 2026's Best Papers with probability 0.07\%; inflated by 2 points, the same paper has probability 1.5\%, 20 times as much, that of an honest paper 3.7 standard deviations above the mean.

\textbf{No variant removes the effect.} With 1\% of submissions inflated by 2 points, undeserved places won by inflation are 18\% of NeurIPS 2026's Best Paper places in the main model and from 15\% (pessimistic level) to 45\% (half-normal inflation) in the variants, in every variant at least 11 times their share of the acceptances (Fig.~\ref{fig:inflated_levers}d). These variants keep their level's reviewer noise without the refit. Each point at NeurIPS 2026 size is simulated from 2,000 replays (1,000 for the chairs and the variants), each point on the grid of submissions from 1,000 to 10,000, and the second review from 10,000.

\section{Computation}\label{app:computation}

\textbf{Each calibration level is a reliability, and each reliability fixes the reviewer noise.} With Gaussian quality and continuous scores, a random paper's scores in two reviews, in SD from the mean, are a standard bivariate normal pair whose correlation is the reliability $\rho^2=\sigma_q^2/(\sigma_q^2+\sigma_\varepsilon^2/R)$, with $\sigma_q=1.2$ the spread of quality (ICLR's spread of mean scores) and $\sigma_\varepsilon$ that of one reviewer's noise. At acceptance rate $\alpha$ each review then rejects $1-P_2(z_\alpha;\rho^2)/\alpha$ of the other's accepted papers, where $z_\alpha=\Phi^{-1}(1-\alpha)$ and $P_2(z;r)$ is the chance that both coordinates of such a pair with correlation $r$ exceed $z$. Solved for $\rho^2$, NeurIPS 2021's 51\% disagreement at its 26.2\% acceptance rate gives the central level, 0.50, and the 57\% that \citet{price2014nips} computed for 2014, at its 22.5\% target rate, the pessimistic level, 0.44. The optimistic level, 0.71, is ICLR's correlation of 0.40 between single reviews \citep{berenslab_iclr}, carried to its 3.7 reviews per paper by the Spearman--Brown formula $Rr/(1+(R-1)r)$. Integer scores and the variants have no such formula, so on each form and in each variant $\sigma_\varepsilon$ is set by simulation to give the disagreement that continuous scores give at the level's reliability and a 26.2\% acceptance rate; on the integer 1--10 form, $\sigma_\varepsilon$ is 2.69, 2.35 and 1.50 at the pessimistic, central and optimistic levels.

\textbf{With continuous scores the chance of Best Papers again decays as a power law, with a positive exponent for any imperfect reliability.} The chairs' call, drawn anew by each review, adds to the noise of the award ordering, so for tiers well above the acceptance bar two reviews' award orderings correlate at $\rho_a^2=\sigma_q^2/(\sigma_q^2+\sigma_\varepsilon^2/R+\sigma_\eta^2)$, 0.45 at the central level. For any constant number of Best Papers the chance then decays like $N^{-(1-\rho_a^2)/(1+\rho_a^2)}$ up to logarithmic factors, by the tail dependence of two correlated Gaussians \citep{ledford1996near}: an exponent of 0.38 at $\rho_a^2=0.45$, and 0.41 when fitted from 1,000 to 100,000 submissions. The exponent is positive whenever $\rho_a^2<1$, so no reliability short of perfect gives the chance a floor. On the integer 1--10 scale the decay is faster, with exponent 0.77, because ever more papers tie for the top mean score and each review's chairs order them by their own call.

\textbf{Every probability, Best Papers again included, is simulated from whole conferences, each reviewed twice with a fixed seed.} A point uses 2,000 to 200,000 replays: 50,000 for the NeurIPS years the text cites, 20,000 to 120,000 for the Best Papers on the grid of submissions, 100,000 to 200,000 at NeurIPS 2014 size and 40,000 at 2026 size for the variants and review forms of Appendix~\ref{app:robustness}, 4,000 for the NeurIPS 2021 replay of Section~\ref{sec:award}, and 20,000 per cell of Table~\ref{tab:levers}. Each simulated curve against submissions is a smoothing spline whose residuals match the simulation error.

\textbf{Beyond 32 reviews per paper, the reviews needed are extrapolated toward the ceiling.} Fig.~\ref{fig:mechanism}b draws every review up to 32 per paper, and beyond that extrapolates toward the ceiling of Fig.~\ref{fig:mechanism}a, where each paper's mean score is its expected score: the overlap's shortfall below the ceiling shrinks as $R^{-0.75}$, a rate checked against exact 64-review runs at three sizes. The Best Papers' target is out of reach from about 70,000 submissions, where their smoothed ceiling falls below it.

\end{document}